\documentclass[10pt,twocolumn,letterpaper]{article}

\usepackage[pagenumbers]{cvpr}  

\usepackage{xspace}
\usepackage{multirow}

\newcommand{\chife}{\ensuremath{\chi_{\mathrm{Fe}}}\xspace}
\newcommand{\rtwo}{\ensuremath{R_2^*}\xspace}
\newcommand{\mvf}{MVF\xspace}
\newcommand{\fwf}{FWF\xspace}
\newcommand{\Cone}{In-house\xspace}

\usepackage{float}    

\definecolor{cvprblue}{rgb}{0.21,0.49,0.74}
\usepackage[pagebackref,breaklinks,colorlinks,allcolors=cvprblue]{hyperref}

\def\confName{CVPR}
\def\confYear{2027}

\title{A Physics-Grounded World Model of Brain Tissue:\\Rendering, Inverting and Intervening on Microstructure in MRI}

\author{
Mert Sisman$^{1,2}$ \quad Seyyed Ali Hosseini$^{3}$ \quad Manxi Xu$^{2}$ \quad Alexandra G.\ Roberts$^{4}$ \\
Nesrine Rahmouni$^{3}$ \quad Alexey V.\ Dimov$^{2}$ \quad Jinwei Zhang$^{5}$ \quad Thanh D.\ Nguyen$^{2}$ \\
Pascal Spincemaille$^{2}$ \quad Pedro Rosa-Neto$^{3}$ \quad Yi Wang$^{2}$ \\[0.5em]
{\normalsize $^{1}$Cornell University \quad $^{2}$Weill Cornell Medicine} \quad $^{3}$McGill University \\
{\normalsize $^{4}$Harvard Medical School and Massachusetts General Hospital \quad $^{5}$University of Massachusetts Amherst}
}

\begin{document}
\setcounter{dbltopnumber}{1}   
\maketitle
\begin{abstract}
An MRI scan can be read as a rendering of tissue microstructure: the signal of a millimeter voxel comes from micrometer-scale sources such as storage iron, myelin sheaths and water.
We build a physics-grounded world model of brain tissue that can be rendered, inverted and intervened on.
A neural operator, trained on 100K simulated microstructures at 0.2 µm, renders multi-echo gradient-echo magnitude and magnetic susceptibility from a voxel's tissue state, including its dependence on fiber orientation.
It reproduces the orientation dependence of the white-matter decay rate measured in three cohorts (1,379 scans).
Inverse rendering (a learned initialization followed by a physics fit) recovers iron, myelin and free-water maps; it outperforms classical and learned baselines on synthetic brains under noise, protocol and generator shifts, and its maps agree with histology in an ex vivo multiple-sclerosis brain.
Intervening on the inferred tissue state through a label-free disease stage produces model-based healthy twins.
On synthetic pairs where the true healthy scan is known, physics twins are more accurate than tissue-space, image-to-image and flow-matching twins at every training-set size, and their change error is only 0.03–0.07 above that of an oracle given each subject's true regional change.
The model is differentiable, so it can also plan MRI acquisitions: Cramér–Rao bounds rank echo schedules for tissue-specific targets, and refitting in vivo scans with retrospectively removed echoes confirms the predicted ranking (Spearman correlation = 0.92).
In Alzheimer's disease, the model attributes signal changes to iron, myelin and water and reveals changes of opposite sign that decay rate alone does not show.
\end{abstract}

\section{Introduction}
\label{sec:intro}

An MRI scan is a rendering: the intensity of every voxel is produced by spins precessing in the magnetic fields created by the tissue inside it, namely paramagnetic iron, diamagnetic myelin wrapped around axons at a particular angle to the scanner field, and water molecules in several compartments.
Computer vision has a mature toolkit for problems of this form: differentiable forward models, inverse rendering, and world models that can be queried under interventions~\cite{mildenhall2020nerf,kato2020differentiable,ha2018world,hafner2023dreamerv3}.
Medical image analysis, by contrast, mostly works with image intensities or with summary parameters such as the relaxation rate \rtwo and the magnetic susceptibility measured by quantitative susceptibility mapping (QSM)~\cite{wang2015qsm}, each of which mixes several tissue sources.

In the multi-echo gradient-echo (mGRE) signal, iron and myelin both accelerate the decay (raise \rtwo), while their susceptibilities have opposite signs; white-matter \rtwo also depends on the angle between fibers and the main field~\cite{lee2010sensitivity,wharton2012fiber}.
A regional \rtwo change can therefore hide opposite-signed changes in its sources.
Established remedies fit phenomenological decay models, assume a linear relation between relaxation and susceptibility ($\chi$-separation~\cite{shin2021chisep,dimov2022susceptibility}), or match voxels against simulated signal dictionaries~\cite{ma2013mrf,csicsman2025microstructure}.
None provides a single model that can be rendered, inverted, intervened on and used to design the measurement.

\begin{figure*}[t]
  \centering
  \includegraphics[width=\textwidth]{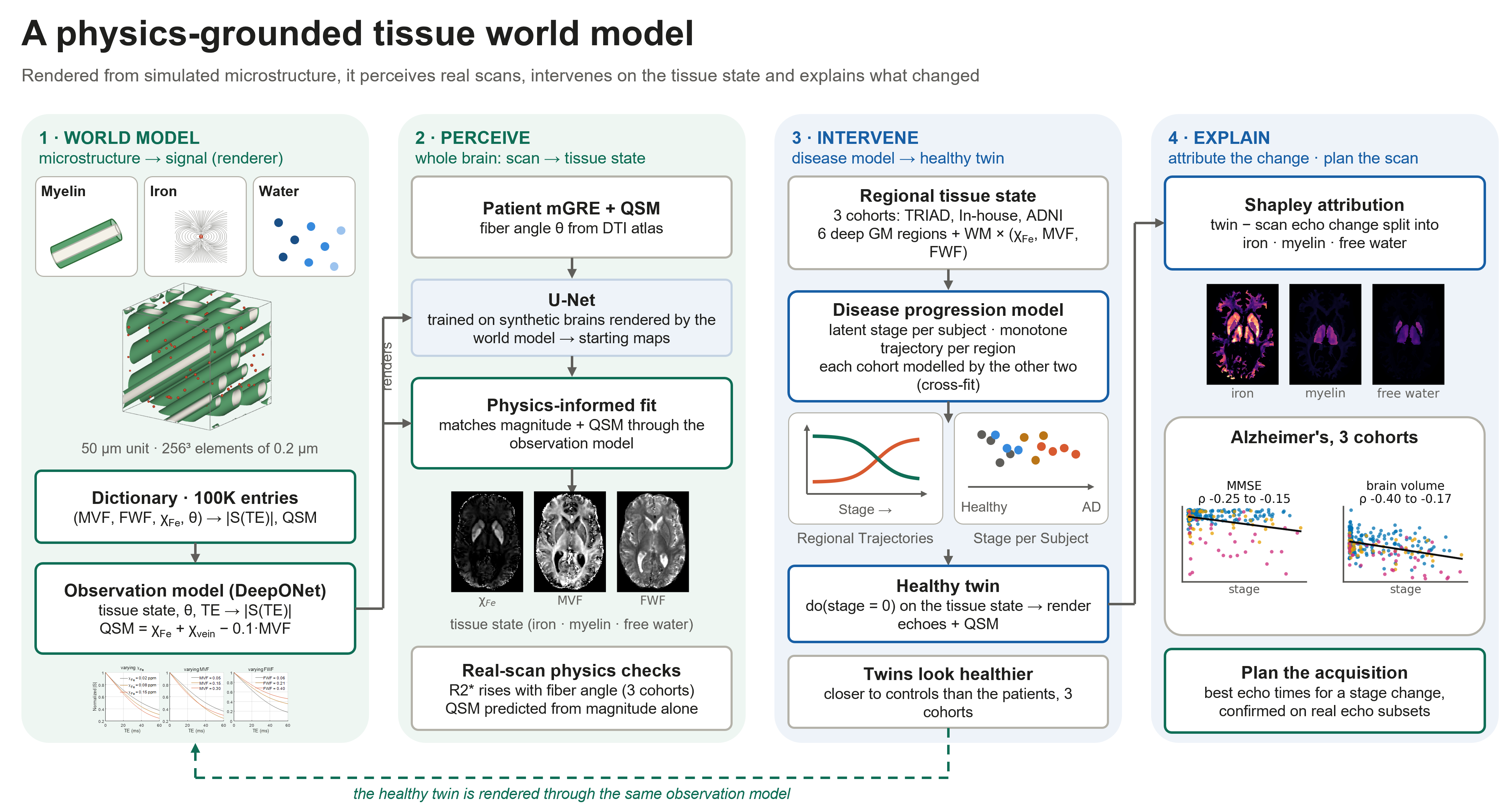}
  \caption{\textbf{Tissue world model.}
  \emph{World model:} simulated microstructures (myelinated fibers, clustered iron, water; 0.2\,\textmu m) form a 100K-entry dictionary from which a DeepONet learns to render mGRE magnitude; a susceptibility model links iron and myelin to QSM.
  \emph{Perceive:} a U-Net trained on brains rendered by the world model initializes a physics fit to the patient's echoes and QSM, giving tissue-state maps.
  \emph{Intervene:} a label-free disease stage, cross-fitted over three cohorts, is set to zero to obtain a healthy twin, rendered through the same model.
  \emph{Explain:} Shapley attribution splits the patient--twin difference into iron, myelin and free water, and the renderer plans the acquisition.}
  \label{fig:overview}
\end{figure*}

We build such a model, a \emph{tissue world model}: a forward model of tissue that can be queried under interventions, without temporal dynamics (\cref{fig:overview}).
Its core is a differentiable renderer: a DeepONet~\cite{lu2021deeponet} trained on 100K microstructure simulations at 0.2\,\textmu m~\cite{csicsman2025microstructure}.
It maps a voxel's tissue state (myelin volume fraction \mvf, free-water fraction \fwf, iron susceptibility \chife, fiber angle and iron clustering) to its mGRE magnitude at any echo time, and is coupled to a susceptibility model.
Around this renderer we implement four capabilities:
\emph{render} (forward simulation of whole brains),
\emph{perceive} (inverse rendering of in vivo scans),
\emph{intervene} (healthy-twin counterfactuals obtained by editing the tissue state and re-rendering), and
\emph{explain} (attribution of observed change to tissue components, and acquisition planning through the renderer's Jacobian).
The renderer and the inverse network are trained on simulations only. The only model fitted to in vivo data, the disease stage, is cross-fitted across three cohorts so that every in vivo result is external.

\noindent Our contributions are:
\begin{itemize}[leftmargin=*,itemsep=1pt,topsep=2pt]
\item A differentiable, fiber orientation-aware renderer of mGRE magnitude and susceptibility learned from a 0.2\,\textmu m microstructure dictionary, which reproduces the measured orientation dependence of white-matter \rtwo in three cohorts.
\item Inverse rendering of whole brains (learned initialization + physics fit), evaluated under controlled noise, protocol, background-decay and generator shifts with ground truth, and against histology ex vivo.
\item Model-based healthy twins obtained by intervening on the tissue state with a label-free, cross-fitted disease stage; on paired synthetic data, where individual twins can be checked, they beat learned twins at every training-set size and approach a regional oracle.
\item Acquisition planning with the world model: Cram\'er--Rao bounds through the renderer rank echo schedules; the predicted ranking of echo placement agrees with refits of 249 in vivo scans with retrospectively removed echoes.
\item An application to Alzheimer's disease (AD) in three cohorts, with Shapley attribution of signal change to iron, myelin and water.
\end{itemize}

\section{Related work}
\label{sec:related}

\paragraph{Inverse rendering and world models.}
Differentiable forward models are inverted by gradient-based optimization throughout graphics and vision~\cite{loper2014opendr,kato2020differentiable,mildenhall2020nerf}, often with a learned initialization or prior.
World models learn environment dynamics that can be rolled out under actions~\cite{ha2018world,hafner2023dreamerv3,bruce2024genie}; counterfactual queries in the causal sense~\cite{pearl2009causality} require a model whose latent state can be set by an intervention.
Medical world models~\cite{yang2025medicalworld,liu2026medicalworld} learn the dynamics of patient states from images or records to simulate treatment outcomes.
Our latent state is physical (tissue composition) and our observation model is distilled from microstructure simulation rather than learned from pixels.

\paragraph{Neural operators and physics emulators.}
DeepONet~\cite{lu2021deeponet} and Fourier neural operators~\cite{li2021fno} learn maps between function spaces; physics-informed networks embed governing equations in training~\cite{raissi2019pinn}.
Our operator is conditioned on tissue state and queried at arbitrary echo times, which makes it usable for protocol transfer and experiment design.

\paragraph{Susceptibility and relaxometry.}
QSM~\cite{liu2011medi,wang2015qsm} and \rtwo mapping are established markers of brain iron~\cite{langkammer2010iron}; both also reflect myelin, and \rtwo depends on fiber orientation~\cite{lee2010sensitivity,wharton2012fiber}.
$\chi$-separation~\cite{shin2021chisep,dimov2022susceptibility} splits susceptibility into para- and diamagnetic sources with a linear relaxometric constant; dictionary matching, as in MR fingerprinting~\cite{ma2013mrf,csicsman2025microstructure}, inverts simulations voxel by voxel.
We compare with both and with a voxelwise network trained on the same dictionary; we use a differentiable renderer instead of a lookup table because fitting, bounds, attribution and counterfactual edits need gradients and continuous queries of the forward model.

\paragraph{Counterfactual medical images.}
Image-to-image networks~\cite{isola2017pix2pix}, structural causal models~\cite{pawlowski2020dscm} and diffusion or flow models~\cite{sanchez2022diffusion,lipman2023flow} synthesize healthy or diseased versions of scans, and counterfactual explanations have been used to interpret and improve Alzheimer's disease classifiers~\cite{oh2022learn,valoor2025counterfactual}.
They operate on intensities and need paired or labeled data; our twins edit a physical tissue state and are rendered by the same physics as the observation.
We compare with image-to-image, flow-matching and tissue-space twins trained on the same pairs.

\paragraph{Disease progression and experiment design.}
Event-based and latent-time models order biomarker changes along a disease axis~\cite{fonteijn2012ebm,jedynak2012progression,young2018sustain,lorenzi2019progression}; we use a monotone latent-stage model on physical tissue parameters, as a means to define interventions.
Cram\'er--Rao bounds guide MRI protocol design~\cite{alexander2008design,zhao2019mrfcrb}; here the bound is computed through a learned microstructure renderer, targeted at disease-related change, and validated in vivo.

\section{Tissue world model}
\label{sec:method}

\subsection{World model: microstructure to signal}
\label{sec:renderer}

\paragraph{Microstructure dictionary.}
We simulate 100K microstructures, each a 51.2\,\textmu m unit discretized into $256^3$ elements of 0.2\,\textmu m, containing myelinated fibers, iron in clusters and water compartments, extending the multiscale simulation of~\cite{csicsman2025microstructure}.
The magnetic field of the myelin sheaths and iron sources is computed element by element, and the 3\,T signal is the sum of the element phases over myelin, axonal/extracellular and free water, each with its own $T_2$ (supplementary \cref{sec:s_impl}).
Each entry is parameterized by \mvf, \fwf, iron susceptibility $\chi_{\mathrm{Fe}}\in[0,0.4]$\,ppm, fiber angle $\theta$ to $B_0$, and iron-cluster occupancy $o\in[0.01,0.3]$, and stores the normalized mGRE magnitude at 21 echo times between 0 and 60\,ms.

\paragraph{Observation model.}
A DeepONet~\cite{lu2021deeponet} with a branch network on the five tissue parameters $p$ (MLP $5{\to}256{\to}256{\to}32$, GELU) and a trunk network on echo time ($1{\to}128{\to}128{\to}32$, GELU) renders
\begin{equation}
  S(p;\mathrm{TE}) = \mathrm{ReLU}\big(\langle b(p),\, t(\mathrm{TE})\rangle\big),
  \label{eq:deeponet}
\end{equation}
so the signal can be queried at any echo time in the dictionary range.
It is trained once on the dictionary (90K entries; held-out RMS error 1.6\% of the initial signal, supplementary \cref{sec:s_impl}) and then frozen.
A voxel's magnitude is $M_0\,S(p;\mathrm{TE})$ with $M_0$ solved in closed form.
Susceptibility follows $\chi = \chi_{\mathrm{Fe}} + \chi_{\mathrm{vein}} - 0.1\,\mathrm{MVF}$ (ppm), linking the paramagnetic and diamagnetic sources to QSM.
Fiber angles come from a diffusion atlas registered to each scan~\cite{mori2005mri}.

\subsection{Perceive: inverse rendering}
\label{sec:inverse}
Given a scan's magnitudes $m(\mathrm{TE})$ and QSM $q$, we estimate $x=(\mathrm{MVF},\mathrm{FWF},\chi_{\mathrm{Fe}},\chi_{\mathrm{vein}},o)$ in every voxel ($S(x;\mathrm{TE})$ denotes \cref{eq:deeponet} at $p=(\mathrm{MVF},\mathrm{FWF},\chi_{\mathrm{Fe}},\theta,o)$ with the atlas angle $\theta$) by minimizing
\begin{equation}
\begin{split}
  \mathcal{L}(x) = {}&\textstyle\sum_{\mathrm{TE}} w_{\mathrm{TE}}\,\| M_0 S(x;\mathrm{TE}) - m(\mathrm{TE})\|^2 \\
  &+ \lambda_q \|\chi(x) - q\|^2 + \lambda_v \|\chi_{\mathrm{vein}} - \chi_{\mathrm{vein},0}\|^2 \\
  &+ \lambda_{\mathrm{TV}}\,\mathrm{TV}_{\mathrm{Huber}}(x),
\end{split}
\label{eq:fit}
\end{equation}
with signal- and vein-aware echo weights $w_{\mathrm{TE}}$, $\lambda_q=0.05$, $\lambda_{\mathrm{TV}}=7{\cdot}10^{-4}$, and Adam~\cite{kingma2015adam} (learning rate $5{\cdot}10^{-3}$, 300 iterations; 24\,s per brain on one H100).
The fit is initialized by a 3D U-Net~\cite{cicek2016unet3d} trained on 276 synthetic whole brains rendered by the world model (\cref{sec:data}, supplementary \cref{sec:s_impl}; input: echoes and QSM; output: \mvf, \fwf, \chife, $\chi_{\mathrm{vein}}$).
The U-Net is fast and accurate in distribution, but only the fit enforces consistency with the observed signal under the scan's own protocol and fiber orientation; we therefore treat the fit as the inverse method and the network as its initialization.

\subsection{Intervene: disease stage and healthy twin}
\label{sec:twin}

\paragraph{Label-free disease stage.}
From the fitted maps we take regional means of \chife, \mvf and \fwf in putamen, pallidum, caudate, thalamus, hippocampus, amygdala and white matter (21 features), z-scored against the baseline scans of cognitively normal (CN) participants of the same cohort after regressing out age and sex.
Each subject $i$ receives a stage $\tau_i\in[0,1]$, and each feature $k$ follows a monotone piecewise-linear trajectory $g_k(\tau)$ with $g_k(0)=0$:
\begin{equation}
  z_{ik} = g_k(\tau_i) + u_i^\top L_k + \varepsilon_{ik},
  \label{eq:stage}
\end{equation}
with two subject-level nuisance factors $u_i$.
The model is fitted by alternating non-negative least squares on a monotone ramp basis (trajectories, both signs allowed), SVD (nuisance) and grid search (stages).
Diagnostic labels are used only to choose these CN reference scans; the trajectories, nuisance factors and stages use no diagnosis or clinical score, and $\tau=0$ means indistinguishable from age- and sex-matched controls.
\emph{Cross-fitting:} each of three in vivo cohorts (\cref{sec:data}) is staged and twinned by a model trained on the other two.
Models are trained on all scans of their two cohorts; repeat scans of a subject share its stage offset, a linear progression in years and its nuisance factors.
The held-out cohort is evaluated on one (baseline) scan per subject.
The reference CN scans are also evaluated; z-scoring each with norms fitted on the other CN participants (5-fold) changes the AUC AD vs CN by at most 0.02.

\paragraph{Healthy twin.}
The intervention $\mathrm{do}(\tau=0)$~\cite{pearl2009causality}, an edit of the stage model rather than of a full structural causal model, changes each region's tissue state by $g(0)-g(\tau_i)$, converted to physical units with the cohort's CN norms.
It is applied as one shift per region in a bounded space ($\mathrm{logit}$ for \mvf and \fwf, multiplicative for \chife), found by bisection so that the region's eroded mean moves by the required amount; within-region texture, anatomy, veins and fiber angles are kept. Other regions, including cortex (excluded from the stage as its changes are likely partial-volume driven; supplementary \cref{sec:s_stage}), are not edited, so the twin removes only the disease change the stage model captures.
The twin is rendered at the scan's own echo times in residual form,
\begin{equation}
\begin{split}
  m_{\mathrm{twin}} &= m + M_0\,\big(S(x_{\mathrm{twin}}) - S(x)\big),\\
  q_{\mathrm{twin}} &= q + \Delta\chi_{\mathrm{Fe}} - 0.1\,\Delta\mathrm{MVF},
\end{split}
\label{eq:twin}
\end{equation}
so all the model does not change is kept as measured.

\subsection{Explain: attribution and acquisition planning}
\label{sec:explain}
\paragraph{Shapley attribution.}
The patient--twin echo difference is attributed to iron, myelin and free water by exact Shapley values~\cite{shapley1953value,lundberg2017shap} over the three components ($2^3$ renders per voxel); the attributions add up to the total.

\paragraph{Acquisition planning.}
For an echo schedule $(\mathrm{TE}_1,\dots,\mathrm{TE}_N)$, the Fisher information of the tissue parameters follows from the renderer's Jacobian (plus the QSM term, whose noise depends on the schedule through the field-map bound).
Projecting its inverse onto the disease direction (patient minus healthy twin per unit stage) gives the smallest stage change detectable at $2\sigma$.
We report its geometric mean over regions relative to the TRIAD protocol, with per-echo noise set by the readout time the echo spacing allows (monopolar, 0.7\,ms flyback), and optimize echo times at fixed train length and count.

\section{Experiments}
\label{sec:experiments}
\begin{figure*}[t]
  \centering
  \includegraphics[width=\textwidth]{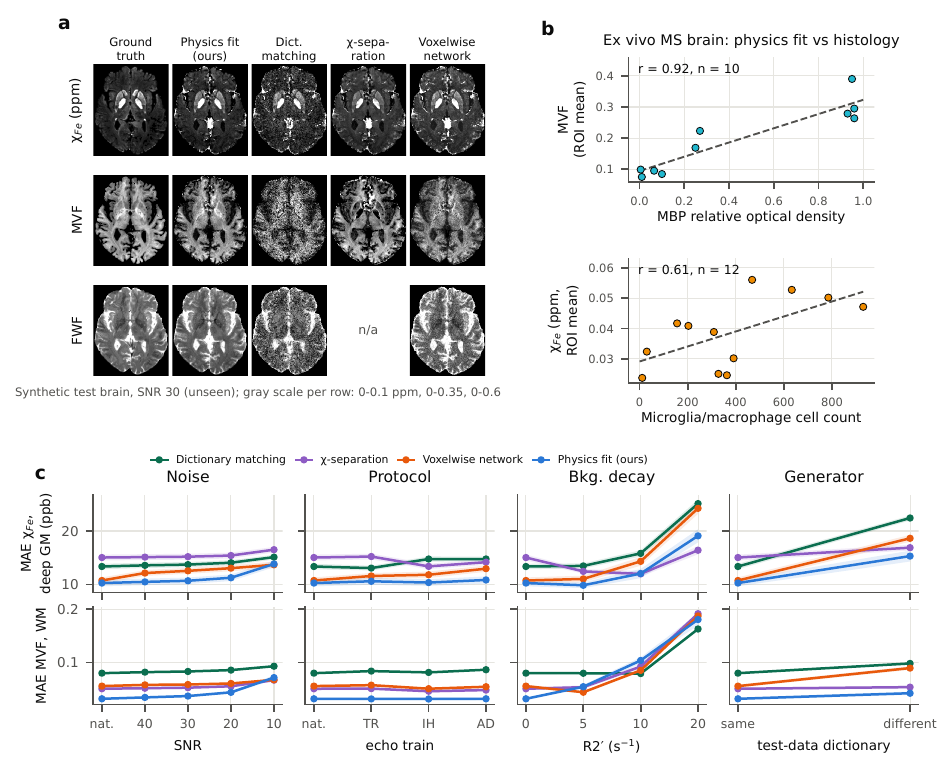}
  \caption{\textbf{Inverse rendering.}
  (a) \chife, \mvf and \fwf of an unseen synthetic test brain at SNR 30: ground truth, the physics fit, dictionary matching (smoothed, QSM-constrained), $\chi$-separation (no \fwf) and a voxelwise network trained on the dictionary.
  (b) Ex vivo multiple-sclerosis brain: physics-fit ROI means vs myelin (MBP optical density) and iron (iron-laden microglia/macrophage count) histology, with least-squares lines.
  (c) Error under controlled shifts: noise, echo train (TRIAD, \Cone, ADNI protocols), unmodeled background decay $R_2'$, and test brains generated with a different dictionary.
  The physics fit has the lowest error in (a) and under most shifts in (c); in (b) its maps track both stains.
  Full figure (accuracy per method, \fwf under shift): supplementary \cref{fig:s_inverse_full}; histology of all methods: \cref{fig:s_exvivo}.}
  \label{fig:inverse}
\end{figure*}
\begin{figure*}[t]
  \centering
  \includegraphics[width=\textwidth]{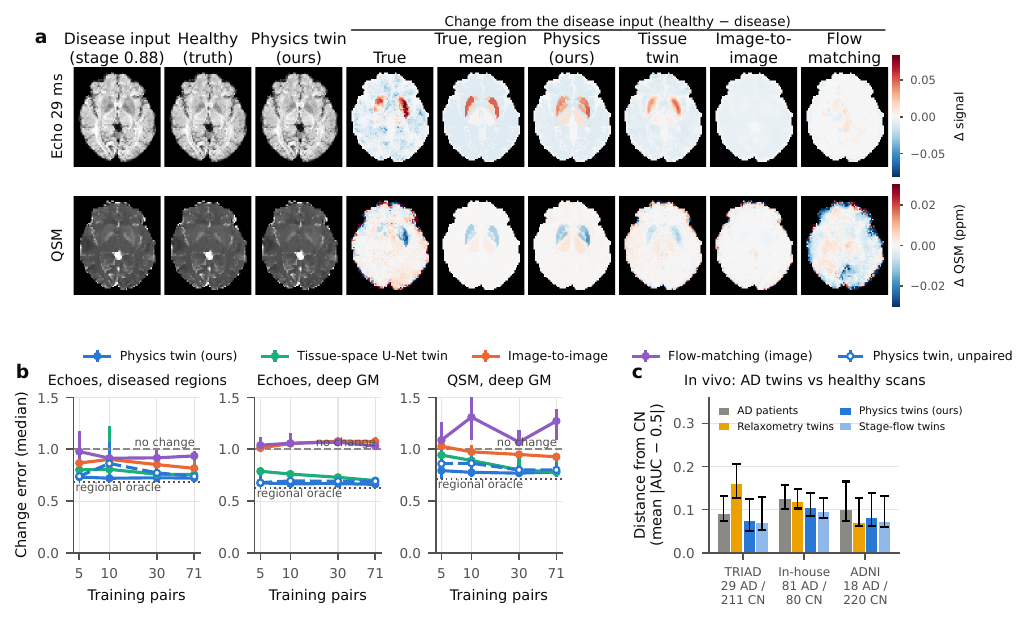}
  \caption{\textbf{Healthy twins.}
  (a) Synthetic test pair (stage 0.88): disease input, true healthy scan and physics twin; changes (late echo, QSM) of the truth, the truth averaged per region (the part a regional model can predict), and each twin.
  (b) Median change error (95\% bootstrap CI; 1 = no change) vs number of training pairs; dashed: physics twin trained without pairing; dotted: regional oracle.
  (c) Distance of AD patients and their twins from CN scans of the same cohort; each cohort is held out from its disease model.
  Panels (a,b) use the generator's stage and learned image-space twins, which need paired training data that exist only in simulation; (c) uses the estimated stage.
  The physics twin has the lowest error at every training-set size, within 0.03--0.07 of the regional oracle.
  Full figure (per-brain errors, in vivo patients' twins): supplementary \cref{fig:s_twins_full}.}
  \label{fig:twins}
\end{figure*}
\begin{figure*}[t]
  \centering
  \includegraphics[width=\textwidth]{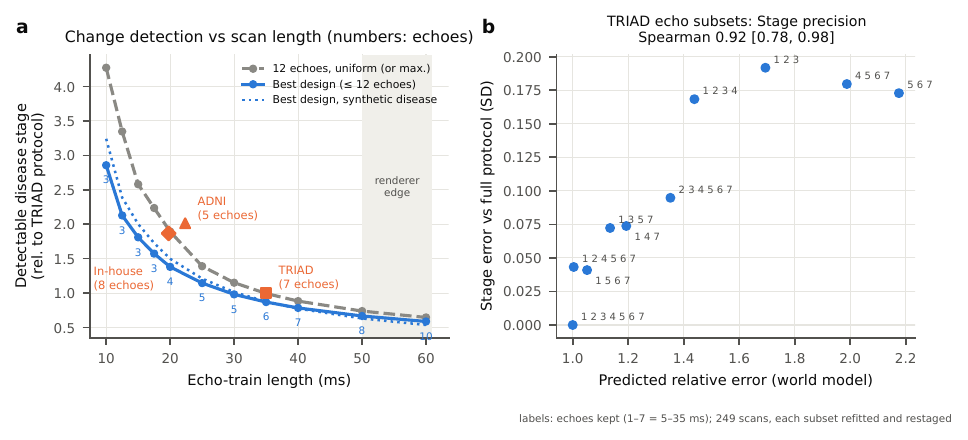}
  \caption{\textbf{Acquisition planning with the world model.}
  (a) Detectable stage relative to the TRIAD protocol (lower is better) vs echo-train length: best design (numbers: echo count), 12 uniform echoes, best design for a synthetic disease direction, and the cohort protocols.
  (b) In vivo validation: TRIAD echo subsets (labels: echoes kept, 1--7 = 5--35\,ms) refitted and restaged; the world model's predicted relative error vs the measured stage error against the full protocol.
  The predicted error ranks the in vivo subsets at $\rho=0.92$ (mono-exponential bound 0.93; echo count or echo times $\le0.55$).
  Full figure: supplementary \cref{fig:s_planning}.}
  \label{fig:planning}
\end{figure*}
\begin{figure*}[t]
  \centering
  \includegraphics[width=\textwidth]{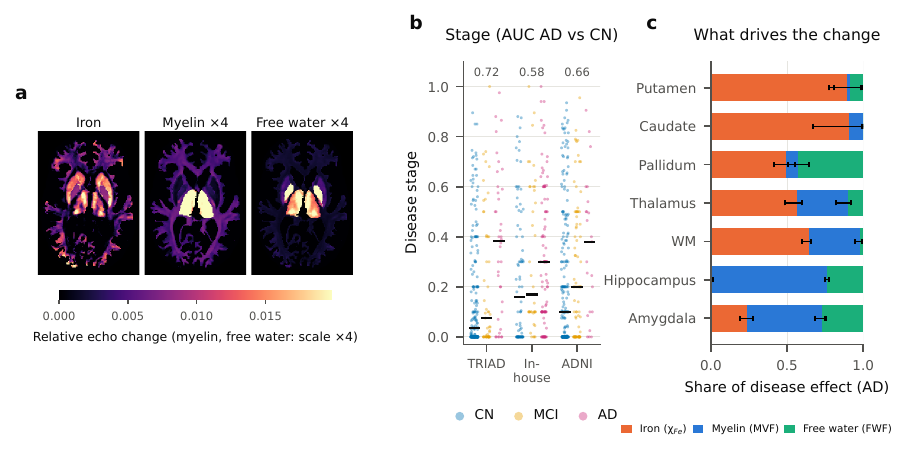}
  \caption{\textbf{Alzheimer's disease.}
  (a) TRIAD AD patient (stage 0.50): Shapley attribution of the rendered patient-vs-twin echo difference to iron, myelin and free water (myelin and free water at 4$\times$ color scale).
  (b) Held-out stage by diagnosis (AUC AD vs CN on top).
  (c) Share of the attributed AD effect per region (median over AD patients; bars: 95\% bootstrap CI).
  Full figure (fitted maps, stage vs MMSE): supplementary \cref{fig:s_ad_full}.}
  \label{fig:ad}
\end{figure*}

\subsection{Data}
\label{sec:data}
\paragraph{In vivo cohorts.}
TRIAD~\cite{hosseini2026triad} (697 scans of 441 subjects, 378 baselines staged; 7 echoes, 5--35\,ms, 1\,mm isotropic), \Cone (275 subjects, cross-sectional; 8 echoes, 3.2--19.8\,ms, 1\,mm isotropic) and ADNI~\cite{jack2008adni} (407 scans of 326 subjects, 324 baselines staged; 5 echoes, 6.7--22.4\,ms, $0.52{\times}0.52{\times}1.8$\,mm), all at 3\,T on varying scanners. All human data were acquired with institutional review board approval and written informed consent (ex vivo: donor or next of kin) and used under the datasets' data-use terms.
QSM is reconstructed as for synthetic data (field fit, ROMEO, PDF, MEDI+0; supplementary \cref{sec:s_impl}); regions come from FastSurfer~\cite{henschel2020fastsurfer}.

\paragraph{Synthetic data.}
276 synthetic whole brains train the U-Net; 119 further subjects, disjoint from them, each give a healthy and a disease scan with identical anatomy, protocol and noise realization (71 train in nested subsets of 5, 10, 30 and 71; 8 validation; 40 test).
The disease follows the directions seen in the in vivo cohorts with region-specific sigmoid onsets in stage, per-subject amplitudes and a smooth within-region random field, so it does not have the regional, stage-linear form our twin assumes.
Synthetic test scans are rendered from the dictionary directly (nearest neighbors), not with the DeepONet used by the fit.
Brains are simulated as in~\cite{sisman2024simulating} from IXI subjects~\cite{ixi} (supplementary \cref{sec:s_impl}).

\subsection{Renderer: orientation dependence of \rtwo}
\label{sec:exp_renderer}
Rendered echoes reproduce the measured contrast (supplementary \cref{fig:s_renderer}a,b).
White matter tests the renderer's orientation physics: measured \rtwo rises by about 2\,s$^{-1}$ from fibers parallel to fibers perpendicular to $B_0$ in all three cohorts, and the renderer with the atlas fiber-angle map reproduces this rise (supplementary \cref{fig:s_renderer}c).
Without the angle the rise is under-predicted even after refitting (1.73 vs 2.03\,s$^{-1}$ with it, paired difference 0.30 [0.28, 0.32], lower in 60/60 TRIAD scans; measured 2.01), and averaging the renderer over fiber angles even reverses the trend. Mono- and bi-exponential decay models have no angle input, so they can describe but not predict this dependence.

\subsection{Inverse rendering}
\label{sec:exp_inverse}
\paragraph{Synthetic brains with ground truth.}
We compare the physics fit with three inversions of the same simulations: dictionary matching (smoothed echoes, matches constrained by QSM), $\chi$-separation (\rtwo $=D(\chi_{\mathrm{pos}}+|\chi_{\mathrm{neg}}|)$, $D$ fitted on synthetic training data) and a voxelwise network that maps any echo train, QSM and fiber angle to \chife, \mvf and \fwf, trained on the dictionary (supplementary \cref{sec:s_impl}).
On 20 unseen test brains the fit is more accurate than all three on every tissue parameter (\cref{tab:inverse}, \cref{fig:inverse}a).
It stays ahead under the echo trains of the three cohorts and when test brains come from a different (homogeneous-iron) dictionary: \chife 15\,ppb vs 17--22, \mvf 0.042 vs 0.054--0.098, \fwf 0.049 vs 0.089--0.127 (\cref{fig:inverse}c; \fwf in supplementary \cref{fig:s_inverse_full}). At SNR 10 the network matches it on \chife and \mvf, and under strong unmodeled background decay all methods degrade and $\chi$-separation matches it.

\begin{table}[t]
  \centering\small
  \caption{\textbf{Synthetic inverse rendering}, reference condition (20 test brains, mean absolute error). Dictionary matching is smoothed and QSM-constrained; the voxelwise network is trained on the dictionary.}
  \label{tab:inverse}
  \resizebox{\linewidth}{!}{%
  \begin{tabular}{@{}lccc@{}}
    \toprule
    Method & \chife deep GM (ppb) & \mvf WM & \fwf \\
    \midrule
    Dictionary matching & 13 & 0.080 & 0.093 \\
    $\chi$-separation & 15 & 0.051 & n/a \\
    Voxelwise network & 11 & 0.056 & 0.074 \\
    Physics fit (ours) & \textbf{10} & \textbf{0.032} & \textbf{0.046} \\
    \bottomrule
  \end{tabular}}
\end{table}

\paragraph{Histology ex vivo.}
In a fixed multiple-sclerosis brain (8 echoes, 5.9--47.3\,ms, $0.47{\times}0.47{\times}0.5$\,mm; atlas fiber angle; same fit settings), regional fitted \mvf follows myelin basic protein optical density ($r=0.92$, 10 ROIs) and \chife follows the count of iron-laden microglia/macrophages ($r=0.61$, 12 ROIs); \cref{fig:inverse}b.
The fitted maps are thus sensitive to the tissue components they model, using ex vivo tissue and with the renderer trained only on simulations; measured \rtwo, which mixes them, tracks either stain less closely ($r=0.59$ myelin, 0.29 iron). The baselines on this specimen are compared in supplementary \cref{sec:s_inverse}.

\paragraph{Identifiability and robustness.}
Because the renderer is differentiable, each voxel's Cram\'er--Rao bound follows from its Jacobian.
From magnitude alone, iron and myelin cannot be separated (error correlation $-1.00$), since both accelerate the decay.
The QSM term, in which they enter with opposite signs, makes them identifiable at the TRIAD protocol (single-voxel SD of \chife 18--28\,ppb; supplementary \cref{tab:s_fisher}), which is why the fit uses both.
The fit is also insensitive to errors in the atlas fiber angle: smooth angle noise of 20$^\circ$ changes regional means by a median of at most 0.11 between-scan SDs (61 TRIAD scans).

\subsection{Healthy twins}
\label{sec:exp_twins}
\paragraph{Synthetic pairs with ground truth.}
We compare the physics twin with three learned twins trained on the same pairs and given the same true stage: an image-to-image network (TE-conditioned residual U-Net), a tissue-space U-Net (predicts the change of the fitted maps, rendered like the physics twin) and a flow-matching twin~\cite{lipman2023flow} on the image residual, all trained on patches and applied to whole brains.
The metric is the change error $\|\hat m-m_{\mathrm{h}}\|/\|m_{\mathrm{d}}-m_{\mathrm{h}}\|$ between twin $\hat m$, true healthy scan $m_{\mathrm{h}}$ and disease scan $m_{\mathrm{d}}$ (1 = no better than no change), on echoes in diseased regions and on echoes and QSM in deep gray matter.

The physics twin is the most accurate at every training-set size (\cref{tab:twins}, \cref{fig:twins}b); only the tissue-space twin catches up on deep gray-matter QSM with all 71 pairs.
The image-to-image and flow-matching twins are no better than making no change in deep gray matter.
Because only a few regional coefficients are learned, the physics twin is flat from 5 to 71 pairs, and estimating them without pairing (pooled healthy and disease snapshots, as in vivo) costs little.
An oracle given each subject's \emph{true} regional change, applied with the same transforms and renderer, reaches 0.68/0.63/0.71, 0.03--0.07 below the physics twin; the rest is within-region variation no regional model can recover (\cref{fig:twins}a).

\begin{table}[t]
  \centering\small
  \caption{\textbf{Synthetic twins} (40 test pairs): median change error (1 = no change) with 5 and all 71 training pairs; DGM = deep gray matter. Oracle: true regional change of each test subject.}
  \label{tab:twins}
  \setlength{\tabcolsep}{3pt}
  \resizebox{\linewidth}{!}{%
  \begin{tabular}{@{}lcccccc@{}}
    \toprule
    & \multicolumn{2}{c}{Echoes, diseased} & \multicolumn{2}{c}{Echoes, DGM} & \multicolumn{2}{c}{QSM, DGM} \\
    \cmidrule(lr){2-3}\cmidrule(lr){4-5}\cmidrule(l){6-7}
    Training pairs & 5 & 71 & 5 & 71 & 5 & 71 \\
    \midrule
    Image-to-image & 0.87 & 0.82 & 1.01 & 1.07 & 1.03 & 0.93 \\
    Flow matching & 0.98 & 0.94 & 1.04 & 1.03 & 1.09 & 1.27 \\
    Tissue U-Net & 0.80 & 0.76 & 0.79 & 0.70 & 0.94 & \textbf{0.78} \\
    Physics, unpaired & 0.74 & 0.74 & 0.68 & 0.69 & 0.86 & 0.80 \\
    Physics (ours) & \textbf{0.73} & \textbf{0.72} & \textbf{0.67} & \textbf{0.66} & \textbf{0.79} & \textbf{0.78} \\
    \midrule
    \textit{Regional oracle} & \multicolumn{2}{c}{\textit{0.68}} & \multicolumn{2}{c}{\textit{0.63}} & \multicolumn{2}{c}{\textit{0.71}} \\
    \bottomrule
  \end{tabular}}
\end{table}

\paragraph{In vivo patients.}
Without ground truth, we ask whether twins of AD patients look like measured CN scans of the same, held-out cohort, using the mean $|\mathrm{AUC}-0.5|$ over 14 regional \rtwo and QSM features (\cref{fig:twins}c).
Physics twins move closer to CN than the patients in all three cohorts (TRIAD 0.089$\to$0.073, \Cone 0.125$\to$0.103, ADNI 0.099$\to$0.080).
A relaxometry twin that removes the regional \rtwo and QSM change predicted by the stage (same regions, stages and training cohorts) overshoots on TRIAD (0.159), is close on \Cone (0.117) and better on ADNI (0.069, $n=18$ AD).
Twins with permuted stages move about as far (supplementary \cref{sec:s_twins}), so this test does not isolate the individual stage; within patients, the own stage brings the twin closer to CN than other patients' stages in 75--83\% of comparisons (null 50\%, $p\le2{\cdot}10^{-5}$), consistent with, not proof of, individual twins.

\subsection{Acquisition planning}
\label{sec:exp_planning}
With noise tied to the readout duration that the echo spacing allows, the ADNI and \Cone protocols have a detectable stage of 2.01$\times$ and 1.87$\times$ that of the TRIAD protocol, while the best 20\,ms design reaches 1.38$\times$ and the best 40\,ms design 0.78$\times$ (\cref{fig:planning}a).
Optimized schedules put the first echo as early as possible ($\approx$3\,ms), space early echoes densely and extend to the train's end (supplementary \cref{fig:s_planning}c); about seven echoes suffice at 40\,ms (\cref{fig:s_planning}d).

\paragraph{Validation in vivo.}
We removed echoes retrospectively from 249 TRIAD scans (38 AD, 211 CN), refitted and restaged every scan for nine subsets, and measured how far the stage moved from its full-protocol value.
The world model's predicted error ranks the subsets as observed (Spearman $\rho=0.92$, 95\% CI 0.78--0.98; \cref{fig:planning}b), far better than echo count, first or last echo time ($\rho\le0.55$); a mono-exponential bound with the same QSM term ranks them equally well ($\rho=0.93$; supplementary \cref{sec:s_planning}), so this validates bound-based planning in general, while the renderer supplies the disease direction in iron, myelin and water that the designs require.

\subsection{Application: Alzheimer's disease}
\label{sec:exp_ad}
Held-out stages separate AD from CN with AUC 0.72 [0.64, 0.81] (TRIAD), 0.58 [0.50, 0.67] (\Cone) and 0.66 [0.56, 0.76] (ADNI) and correlate with MMSE ($\rho=-0.25$, $-0.20$, $-0.15$; \cref{fig:ad}b; supplementary \cref{fig:s_ad_full}d).
Shapley attribution assigns the AD effect in putamen and caudate mostly to iron, in thalamus to iron and myelin, and in hippocampus to myelin (\cref{fig:ad}a,c). On synthetic single-component changes, attribution recovers iron changes most reliably (supplementary \cref{sec:s_shapval}).
In the thalamus, fitted iron decreases and \mvf increases, against common expectation; this follows the measurement (supplementary \cref{sec:s_stage}): measured thalamic susceptibility is lower in AD in all cohorts (z $-0.56/-0.52/-0.37$) while \rtwo is not, which the renderer can only explain with more diamagnetic tissue. Since \chife and \mvf errors are coupled, we read this as thalamic \rtwo hiding opposite-signed component changes.
The stage shares most of its AD signal with atrophy: brain volume alone separates better (AUC 0.76--0.85), and adjusting for it lowers the stage's AUC to 0.50--0.64 (supplementary \cref{sec:s_stage}); we use it to decompose the AD effect into tissue components and do not propose it as a diagnostic biomarker.

\section{Discussion and conclusion}
\label{sec:conclusion}

\paragraph{Uses of healthy twins.}
A twin keeps everything about the scan except the modeled disease effect, so the scan--twin difference is that patient's disease effect in scanner units, not a deviation from a control population that also mixes anatomy, protocol and site.
Here it served as the target of attribution and of acquisition design; setting $\tau\to\tau-\delta$ instead of zero would render a slowed disease in each patient and, with the Cram\'er--Rao bound, size a trial before it is run.

\paragraph{Limitations.}
The dictionary's iron model limits late-echo accuracy in high-iron gray matter, the QSM link ignores myelin anisotropy, an iron increase partly leaks into \mvf, and \chife, \mvf and \fwf are best interpreted regionally (supplementary \cref{sec:s_renderer,S-sec:s_inverse}); \fwf is the slowly decaying gradient-echo compartment, not diffusion free water.
Individual twins are validated in simulation, the disease stage is estimated from single scans and shares most of its AD signal with atrophy, histology covers one specimen, and acquisition planning is validated retrospectively; prospective and $k$-space-level design are future work.

\paragraph{Conclusion.}
A renderer learned from micrometer-scale tissue simulations turns brain MRI into a world model that can be rendered, inverted, intervened on and used to design the measurement.
Its physics shows in the orientation dependence of in vivo \rtwo and in histology, its twins approach a regional oracle with five training pairs, its bounds rank in vivo echo schedules, and it decomposes Alzheimer's disease effects into components that \rtwo conflates. Code, weights and synthetic data will be released.

\section*{LLM Usage Statement}
Claude (Anthropic) assisted with implementing analysis and figure-generation scripts, processing data, and editing the manuscript text. All methods, experiments, results, and claims were designed, conducted, and verified by the authors, who take full responsibility for them.
{
    \small
    \bibliographystyle{ieeenat_fullname}
    \bibliography{main}
}

\setcounter{section}{0}\setcounter{figure}{0}\setcounter{table}{0}
\renewcommand{\thefigure}{S\arabic{figure}}
\renewcommand{\thetable}{S\arabic{table}}
\renewcommand{\thesection}{S\arabic{section}}
\renewcommand{\dbltopfraction}{0.95}\renewcommand{\dblfloatpagefraction}{0.7}\setcounter{dbltopnumber}{2}
\renewcommand{\topfraction}{0.95}\renewcommand{\textfraction}{0.05}\renewcommand{\floatpagefraction}{0.7}
\maketitlesupplementary

\section{Implementation details}
\label{sec:s_impl}

\paragraph{Microstructure dictionary.}
The simulation extends the work in~\cite{csicsman2025microstructure}.
Fibers are circles packed in a 2D frame of $512^2$ elements of 0.2\,\textmu m (radii 0.6--5.1\,\textmu m) at 10 packing densities, extruded to 3D and rotated by the fiber angle $\theta$ about an axis perpendicular to $B_0$; the central $256^3$ elements (51.2\,\textmu m) are analyzed.
For each density we draw 1,000 configurations: g-ratio $\sim U(0.5,1)$, $\theta\sim U(0^\circ,90^\circ)$, bulk iron susceptibility $\chi_{\mathrm{Fe}}\sim U(0,0.4)$\,ppm, iron occupancy $o\sim\log U(0.01,0.3)$ and an iron cluster radius from $\{0,0.4,0.8,1.6,3\}$\,\textmu m (0 = single elements).
Myelin sheaths are hollow cylinders with isotropic and anisotropic susceptibility of $-0.1$\,ppm each, and their field is computed analytically per fiber~\cite{wharton2012fiber}.
Iron occupies a fraction $o$ of the extracellular space, either as single elements or as spherical clusters placed at random; every occupied element has susceptibility $\chi_{\mathrm{Fe}}/\mathrm{IVF}$ (IVF the realized occupied volume fraction), so the bulk susceptibility equals $\chi_{\mathrm{Fe}}$ while the pattern stays sparse at any iron level.
The iron field is the FFT dipole convolution of this pattern (2$\times$ zero padding).
The signal at $B_0=3$\,T is $\sum_j w_j e^{-\mathrm{TE}/T_{2,j}} e^{-i\gamma B_0 \Delta B_j \mathrm{TE}}$ over elements $j$ (static dephasing, no diffusion), with axonal/extracellular water ($T_2=70$\,ms) and myelin water ($T_2=16$\,ms, relative proton density 0.5), computed from a 20,000-bin histogram of the field.
Each configuration is mixed with 10 free-water fractions \fwf $\sim U(0,1)$ ($T_2=2$\,s), giving $10\times1000\times10=100$K entries; magnitudes are stored at 21 echo times (0--60\,ms, 3\,ms steps), normalized to TE $=0$.
\mvf $=\mathrm{FVF}(1-g^2)$, with the fiber volume fraction corrected for free water.

\paragraph{Renderer.}
DeepONet inputs are scaled as [\mvf, \fwf, $\chi_{\mathrm{Fe}}/0.3$, $\theta/90^\circ$, log-occupancy scaled to [0,1]]; echo time is scaled by 60\,ms.
The branch maps the five parameters to 32 coefficients and the trunk maps echo time to 32 basis functions (two hidden layers each, widths 256 and 128, GELU); the output is the ReLU of their inner product, which keeps the magnitude non-negative.
Because the trunk depends only on echo time, it is evaluated once per echo train, and each voxel then costs one branch pass.
The 100K dictionary entries are split at random into 90K for training and 10K for validation.
Training minimizes the mean squared error over the 21 echoes with Adam (learning rate $10^{-3}$, weight decay $10^{-5}$, batch 1024, learning rate halved after 5 epochs without validation improvement) for 500 epochs, keeping the weights with the lowest validation error.
On the validation entries the RMS error is 0.016 (signal normalized to 1 at TE $=0$), 0.017 on the high-iron subset ($\chi_{\mathrm{Fe}}>0.15$\,ppm), and the mean relative $\ell_1$ error over the echo train is 2.2\%.
The renderer is not conditioned on the iron cluster radius and averages over it: the validation RMS error is 0.010--0.012 for radii 0.4--1.6\,\textmu m and 0.020--0.022 for single-element sources and 3\,\textmu m clusters.
At low free water the rendered \rtwo increases monotonically with $\chi_{\mathrm{Fe}}$ at every occupancy, as in the dictionary itself.
During inverse rendering the weights are frozen. When no fiber-angle map is available, the signal is averaged over eight angles weighted by $\sin\theta$ (isotropic fiber orientations).

\paragraph{Inverse rendering.}
U-Net: 3D, 4 output channels (\mvf, \fwf, \chife, $\chi_{\mathrm{vein}}$; no occupancy), trained once on $96{\times}96{\times}32$ patches of 276 synthetic brains (6135 training, 902 validation patches).
Each echo is encoded with its echo time by a shared voxelwise MLP and averaged over echoes, so any number of echoes is accepted; QSM enters through a separate convolutional stem.
The encoder--decoder has three resolution levels (64--256 channels, 512 at the bottleneck) of residual blocks whose instance normalization is modulated by the voxel size (AdaIN), with sigmoid outputs for \mvf and \fwf and softplus outputs for the susceptibilities.
It is trained with a masked smooth-$\ell_1$ loss (Adam), and the exponential moving average of the weights (decay 0.999) is used.
Fit: \cref{eq:fit} with closed-form $M_0$, Huber-TV, occupancy fitted; 1.7\,s (U-Net) + 22\,s (fit) per brain on one H100.
Baselines: dictionary matching 2.7\,s, $\chi$-separation 1.2\,s.
Voxelwise network: each echo (TE/60\,ms, magnitude normalized by its RMS over echoes) passes a shared 3-layer MLP (width 128); masked mean and max pooling over echoes, concatenated with QSM/0.3 and $\theta/90^\circ$, feed a 4-layer MLP (width 256) that outputs \mvf, \fwf and $\chi_{\mathrm{Fe}}/0.3$. It is trained on the 90K training dictionary entries only (smooth-$\ell_1$, AdamW, 40K steps of 4096) with, per sample, a uniform echo train of 3--16 echoes (first $U(0,5)$\,ms, last $U(15,60)$\,ms; cubic spline of the dictionary echoes), an $M_0$ scale $U(0.3,3)$, Gaussian noise at SNR log-$U(8,200)$ relative to the first echo, and QSM $=\chi_{\mathrm{Fe}}-0.1\,\mathrm{MVF}$ plus noise of SD $U(0,0.03)$\,ppm; it is applied voxel by voxel (held-out dictionary MAE: \chife 12.6\,ppb, \mvf 0.059, \fwf 0.041).
Dictionary matching: the dictionary signals are interpolated (cubic spline) to the scan's echo times, and each voxel's echoes, after a normalized Gaussian convolution inside the brain mask ($\sigma=1$ voxel), are matched by cosine similarity (scale-free, so $M_0$ is implicit) against entries within $\pm5^\circ$ of the voxel's fiber angle and with $|\chi_{\mathrm{Fe}}-0.1\,\mathrm{MVF}-q|<0.03$\,ppm ($q$ the measured QSM; all angle-matched entries if none qualify); the best entry gives \mvf, \fwf and \chife.
$\chi$-separation: \rtwo from an $S^2$-weighted log-linear mono-exponential fit over all echoes, and per voxel \rtwo $=D(\chi_{\mathrm{pos}}+|\chi_{\mathrm{neg}}|)$, $q=\chi_{\mathrm{pos}}-|\chi_{\mathrm{neg}}|$, solved in closed form ($\chi_{\mathrm{pos}},|\chi_{\mathrm{neg}}|\ge0$) with \chife $=\chi_{\mathrm{pos}}$ and \mvf $=|\chi_{\mathrm{neg}}|/0.1$ (the renderer's diamagnetic myelin term); no \fwf. $D=470$\,ppm$^{-1}$s$^{-1}$ is fitted by least squares over brain voxels of the synthetic training pairs, without offset; the literature constant saturates \mvf (error 0.133) and a per-scan constant fails.
Learned twins share one backbone: a 3D residual U-Net with the U-Net's TE-conditioned echo stem and a QSM stem, three levels (64--256 channels, 512 at the bottleneck), AdaIN conditioning on voxel size and the true stage, and a TE-conditioned per-echo output head, so any echo train is accepted.
They are trained on $96{\times}96{\times}32$ patches of the nested training subsets with the same budget for every subset (Adam, learning rate $10^{-4}$, batch 8, 30K iterations; checkpoint with the lowest validation loss of the weight EMA on the 8 validation pairs) and applied to whole brains with a sliding window.
The image-to-image network predicts the healthy echoes and QSM as a residual on the disease scan, with a smooth-$\ell_1$ loss weighted half on echoes and half on QSM (QSM differences are about 10$\times$ larger).
The flow-matching twin~\cite{lipman2023flow} learns the velocity from Gaussian noise to the scaled residual (healthy $-$ disease), conditioned on the disease scan, stage and flow time (same echo/QSM weighting, squared error), and samples it with 16 Euler steps.
The tissue-space twin uses the same backbone on the disease scan's fitted \mvf, \fwf and \chife maps plus region one-hot labels, predicts their change (squared error weighted by the spread of each map's change; batch 4, 20K iterations, cosine learning-rate schedule), and is rendered through the DeepONet exactly like the physics twin.
In vivo cohorts, scans per diagnosis (CN / mild cognitive impairment (MCI) / AD / other): TRIAD 402/151/85/59, \Cone 134/39/102/0 (CN includes 54 with subjective cognitive decline), ADNI 235/133/36/3.

\paragraph{Synthetic brains.}
Synthetic brains follow~\cite{sisman2024simulating}. Each starts from the T1-, T2- and PD-weighted scans of one IXI subject~\cite{ixi}, segmented into gray matter, white matter and CSF with FSL FAST~\cite{zhang2001fast}; deep gray-matter nuclei come from the Allen human brain atlas~\cite{ding2016allen}, skull, air and soft tissue from the SPM tissue probability maps~\cite{ashburner2009spm}, and vein partial volumes from a vein atlas~\cite{ward2018vein}, all registered nonlinearly through MNI space with ANTs SyN~\cite{avants2009ants}.
Healthy tissue maps: \mvf from T1/T2, scaled to a white-matter median of 0.25 and clipped at 0.5; \fwf from T2, normalized to CSF; $\theta$ from the principal eigenvector of the ICBM152 diffusion tensor atlas~\cite{mori2005mri} warped to the subject.
\chife starts from regional values (ppm: caudate 0.044, putamen 0.043, globus pallidus 0.121, thalamus 0.025, red nucleus 0.09, dentate 0.162, substantia nigra/subthalamic nucleus 0.121, white matter 0.01, cortex 0.02), each scaled by $U(0.9,1.1)$ per subject and modulated voxel by voxel by the subject's $R_1$ and $R_2$ texture; partial volumes come from smoothed masks.
Iron occupancy is drawn per region, $\log U(0.02,0.2)$.
Veins come from a vein frequency atlas~\cite{ward2018vein} (raised to a power $U(1.3,1.7)$), with susceptibility from OEF and CBV maps generated from the gray/white-matter segmentation with a simple blood-flow model and venous \rtwo from a relaxivity of $U(150,300)$\,Hz/ppm; skull ($-2.1$\,ppm) and air (9.2\,ppm) are scaled by $U(0.9,1.1)$.
The tissue maps are rendered by inverse-distance weighting of the 16 nearest dictionary entries in the normalized 5D parameter space (weights 1, 1, 2, 0.5, 1 for \mvf, \fwf, \chife, $\theta$, occupancy), and the rendered parameters are the ground truth.
Magnitudes are spline-interpolated to a uniform echo train of 3--16 echoes, first echo $U(0,5)$\,ms, last echo $U(15,60)$\,ms, and scaled by a spoiled gradient-echo $M_0$ from PD and $R_1$ (flip angle $U(10^\circ,20^\circ)$, TR = last echo + 2\,ms).
The phase is the dipole field of the total susceptibility at 3\,T.
Complex Gaussian noise has $\sigma$ equal to the median first-echo brain magnitude divided by an SNR of $U(80,120)$.
QSM (synthetic and in vivo data alike): nonlinear multi-echo field fitting~\cite{liu2013nonlinear}, ROMEO unwrapping~\cite{dymerska2021romeo}, PDF background removal~\cite{liu2011pdf}, and MEDI+0 dipole inversion~\cite{liu2011medi,liu2018medi0} with a CSF zero reference and mSMV filtering~\cite{roberts2024msmv}.

\paragraph{Pairs.}
Pairs use 119 further IXI subjects, disjoint from those of the U-Net training brains; the disease scan has stage $U(0.1,1)$.
Pairs share every random draw (anatomy, susceptibility, veins, protocol, flip angle, SNR, noise realization), so the two scans differ only by the tissue change.
\emph{v1} (supplement only): regional changes linear in stage, shared by all subjects, which is the same form as the twin's disease model.
\emph{v2} (main paper): in vivo AD directions (deep gray-matter iron up, thalamic iron down and myelin up, deep gray-matter free water down, white-matter iron down), per-region and per-component sigmoid onsets (width 0.1 stage units), per-subject log-normal amplitudes (SD 0.3) and a within-region random field $1+0.5Z$ ($Z$ smooth Gaussian, 10\,mm FWHM).
Stage-1 amplitudes (relative change of \chife and \mvf, absolute change of \fwf; onset stage in parentheses):
putamen \chife $+30\%$ (0.30), caudate $+20\%$ (0.35), globus pallidus $+10\%$ (0.50), thalamus \chife $-15\%$ (0.50) and \mvf $+10\%$ (0.45), white matter \chife $-15\%$ (0.65);
\fwf $-0.02$ in putamen, caudate and pallidus and $-0.03$ in thalamus (0.50--0.55), $+0.02$ in white matter and $+0.03$ in cortex (0.40).

\paragraph{In vivo twin baseline.}
The relaxometry twin regresses, per region, measured \rtwo and QSM on stage, age (and cohort) in the two training cohorts and removes the stage term: echo $\times\exp(b_{R_2^*}\tau_0\,\mathrm{TE})$, QSM $-\,b_{\mathrm{QSM}}\tau_0$.

\section{Renderer}
\label{sec:s_renderer}
\begin{figure*}[!tp]
  \centering
  \includegraphics[width=0.78\textwidth]{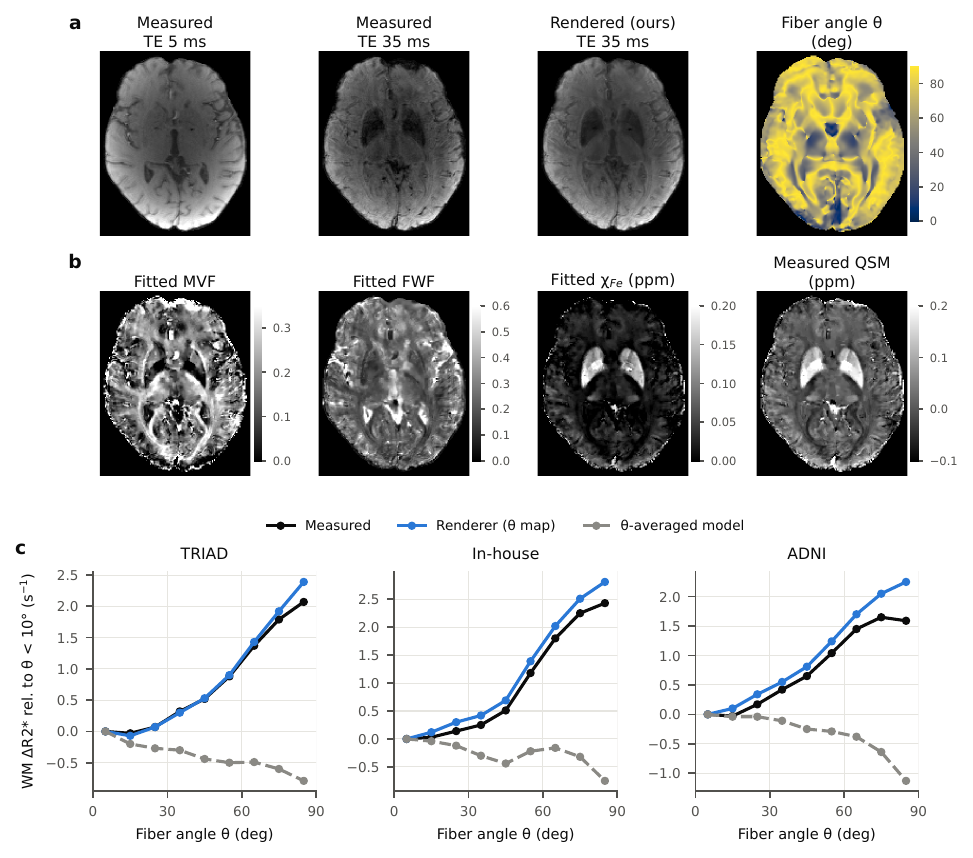}
  \caption{\textbf{Renderer on in vivo data.}
  (a) Measured TRIAD echoes at 5 and 35\,ms, the 35\,ms echo rendered from the fitted tissue state, and the atlas fiber angle.
  (b) Fitted \mvf, \fwf and \chife, and measured QSM.
  (c) White-matter \rtwo relative to fibers parallel to $B_0$ ($\theta<10^\circ$) vs fiber angle, in three cohorts: measured, renderer with the angle map, and the same model averaged over orientations (not refitted).}
  \label{fig:s_renderer}
\end{figure*}

\Cref{fig:s_renderer} shows the renderer on an in vivo scan and the orientation dependence of white-matter \rtwo (\cref{sec:exp_renderer}).

\paragraph{Fiber angle, refitted.}
In magnitude-only fits of 60 TRIAD scans (constant start), the white-matter \rtwo rise from parallel to perpendicular fibers is 2.01\,s$^{-1}$ measured, 2.03 predicted with the angle map and 1.73 when the model is refitted without it: the tissue maps then absorb most, but not all, of the orientation effect.

\paragraph{Held-out echoes.}
Holding echoes out of the fit and predicting them, the renderer is less accurate than voxelwise mono- and bi-exponential fits in gray matter, most at late echoes in high-iron nuclei (\cref{tab:s_heldout}); in white matter it is on par, and on the shorter In-house and ADNI echo trains the gap is small.
Uniform echo weights in the fit narrow the gap without changing the tissue maps.
We attribute the remainder to the dictionary's iron model in high-iron gray matter.
\begin{table}[H]
  \centering\footnotesize\setlength{\tabcolsep}{3pt}
  \caption{\textbf{Held-out echoes}: median normalized RMS error of the renderer relative to the better of mono- and bi-exponential fits ($>$1: renderer worse). TRIAD: SNR-weighted fit (697 scans) and uniform weights (50 scans).}
  \label{tab:s_heldout}
  \resizebox{\columnwidth}{!}{\begin{tabular}{lcccccc}
    \toprule
    & \multicolumn{2}{c}{TRIAD} & \multicolumn{2}{c}{TRIAD, uniform} & In-house & ADNI \\
    Held-out echo & 20\,ms & 35\,ms & 20\,ms & 35\,ms & 19.8\,ms & 22.4\,ms \\
    \midrule
    Putamen & 1.08 & 1.59 & 1.03 & 1.35 & 1.12 & 1.02 \\
    Pallidum & 1.23 & 2.06 & 1.08 & 1.64 & 1.31 & 1.11 \\
    Caudate & 1.12 & 1.58 & 1.07 & 1.50 & 1.06 & 0.97 \\
    Thalamus & 1.14 & 1.53 & 1.04 & 1.39 & 1.01 & 0.95 \\
    White matter & 1.04 & 1.19 & 1.03 & 1.10 & 0.97 & 0.93 \\
    Cortex & 1.44 & 1.63 & 1.19 & 1.37 & 1.10 & 1.06 \\
    \bottomrule
  \end{tabular}}
\end{table}

\paragraph{Susceptibility from magnitude.}
A magnitude-only fit predicts measured regional QSM (putamen $r=0.92/0.94/0.93$, pallidum 0.85/0.88/0.87 in TRIAD/\Cone/ADNI), but measured \rtwo correlates with measured QSM equally well, and predicted values are compressed; we therefore report it as a consistency check only.

\section{Inverse rendering}
\label{sec:s_inverse}
\begin{figure*}[!tp]
  \centering
  \includegraphics[width=\textwidth,height=0.95\textheight,keepaspectratio]{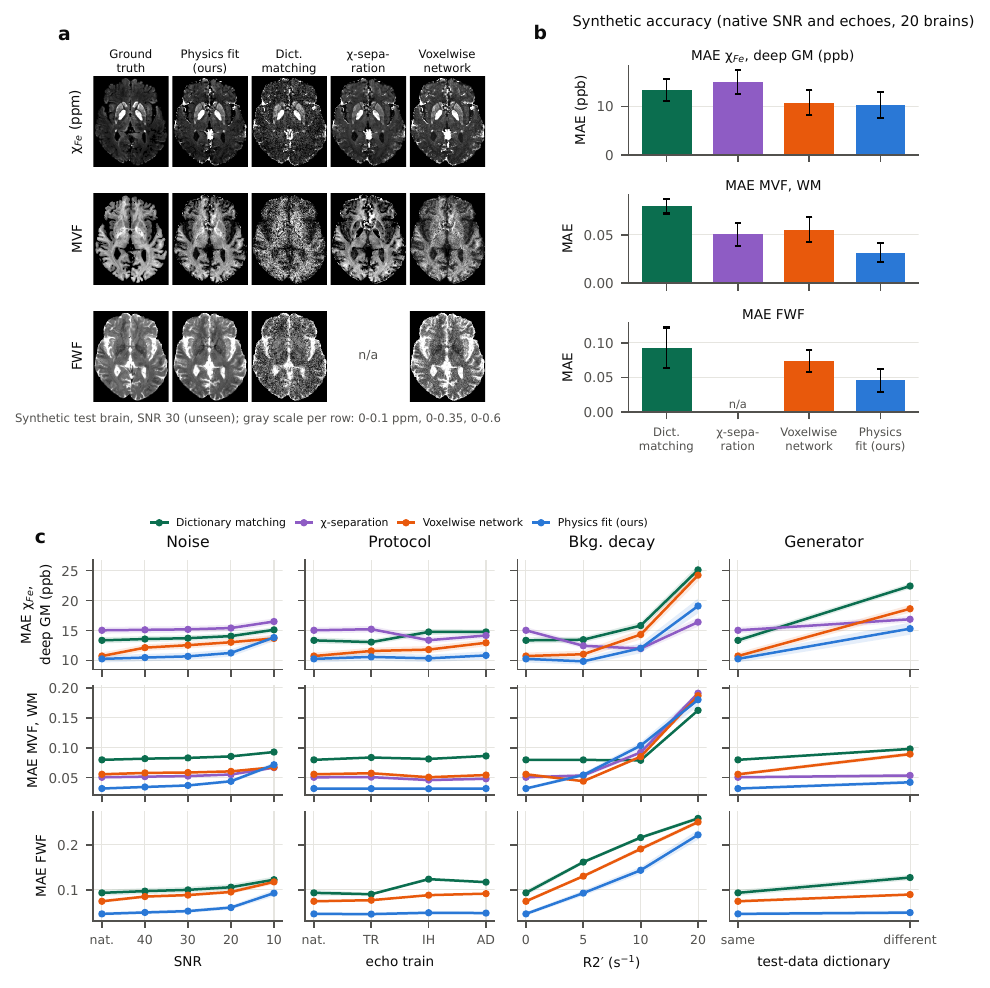}
  \caption{\textbf{Full version of main \cref{fig:inverse}. Inverse rendering.}
  (a) \chife, \mvf and \fwf of an unseen synthetic test brain at SNR 30: ground truth, the physics fit, dictionary matching (smoothed, QSM-constrained), $\chi$-separation (no \fwf) and a voxelwise network trained on the dictionary.
  (b) Mean absolute error over 20 test brains at native SNR and echo times (mean $\pm$ SD).
  (c) Error under controlled shifts: noise, echo train (TRIAD, \Cone, ADNI protocols), unmodeled background decay $R_2'$, and test brains generated with a different dictionary.}
  \label{fig:s_inverse_full}
\end{figure*}

\Cref{fig:s_inverse_full} shows all panels of the inverse-rendering figure.
\paragraph{Error coupling.}
On synthetic brains the fit's \chife and \mvf errors are anti-correlated (voxel $r=-0.58$ deep gray matter, $-0.55$ thalamus, $-0.52$ white matter; regional means $-0.70$); $\chi$-separation and dictionary matching show the same sign. Biases are small (thalamus $-2.5$\,ppb \chife, $+0.006$ \mvf).
On synthetic pairs the fit recovers the sign of every simulated change (iron increase, white-matter myelin loss with slope 1.00, free-water increase); an iron increase still leaks into a spurious \mvf increase of about half its size in iron-rich nuclei.

\paragraph{Identifiability.}
\Cref{tab:s_fisher} gives the Cram\'er--Rao bound of one voxel (Fisher information through the renderer at the TRIAD protocol, SNR 50, QSM noise 0.02\,ppm, occupancy prior SD 0.3; fitted states of 10 TRIAD AD patients).
From magnitude alone \chife and \mvf are not separable (posterior correlation $-1.00$, SDs of several ppm); the QSM term makes them identifiable.
Even then single voxels are weakly determined for \mvf and \fwf; the shorter In-house and ADNI protocols raise all SDs 1.7--2.5$\times$.
A Laplace analysis of the fit gives one-voxel SDs 3--10$\times$ larger than its actual errors on synthetic brains, so voxel-level precision comes from the U-Net initialization and spatial regularization; a constant start raises the errors (\chife 12.7 vs 10.3\,ppb, \mvf 0.074 vs 0.032).
Refits with injected noise underestimate the errors about tenfold: the remaining error is bias (model and regularization), not noise, which is also why the fit's error correlation is negative while the noise-only bound predicts a positive one.
We therefore interpret the maps at the regional level.
\emph{Fiber-angle errors:} refitting 61 TRIAD scans with spatially smooth noise added to the atlas angle map (SD 10$^\circ$ / 20$^\circ$) changes regional means by a median of at most 0.04 / 0.11 between-scan SDs (largest for white-matter \fwf; $\le$0.04 for \chife) and keeps them correlated with the standard fit at $r\ge0.995$ across scans.
The QSM link $\chi=\chi_{\mathrm{Fe}}+\chi_{\mathrm{vein}}-0.1\,\mathrm{MVF}$ is isotropic; myelin's anisotropic susceptibility enters the magnitude renderer but not this term, which may bias white-matter \mvf and \chife.
\begin{table}[H]
  \centering\footnotesize\setlength{\tabcolsep}{3pt}
  \caption{\textbf{Single-voxel Cram\'er--Rao SDs} at the TRIAD protocol with the QSM term (magnitude only: $\rho=-1.00$, \chife SD 2.1--3.2\,ppm). Regional means are far more precise than single voxels, but their error is dominated by spatially correlated bias, not by this bound.}
  \label{tab:s_fisher}
  \resizebox{\columnwidth}{!}{\begin{tabular}{lcccc}
    \toprule
    Region & \mvf & \fwf & \chife (ppb) & $\rho(\chi_{\mathrm{Fe}},\mathrm{MVF})$ \\
    \midrule
    Putamen & 0.26 & 0.11 & 26 & 0.60 \\
    Pallidum & 0.27 & 0.06 & 28 & 0.56 \\
    Caudate & 0.23 & 0.15 & 24 & 0.66 \\
    Thalamus & 0.18 & 0.20 & 18 & 0.51 \\
    Hippocampus & 0.17 & 0.20 & 18 & 0.53 \\
    White matter & 0.19 & 0.19 & 19 & 0.52 \\
    \bottomrule
  \end{tabular}}
\end{table}

\paragraph{In vivo tests that do not separate the methods.}
Test--retest reliability (TRIAD CN, $\sim$1 year): $\chi$-separation and dictionary matching are as or more reliable than the fit for iron (putamen ICC 0.97 vs 0.95); reliability rewards stability, not accuracy.
Removing echoes from the same scan shifts the fit's white-matter \fwf (1.5\,SD for $\le$20\,ms).
In TRIAD CN ($n=260$, 20--86 years) all methods show iron increasing with age (putamen $\rho\approx0.52$).

\begin{figure*}[!tp]
  \centering
  \includegraphics[width=0.85\textwidth]{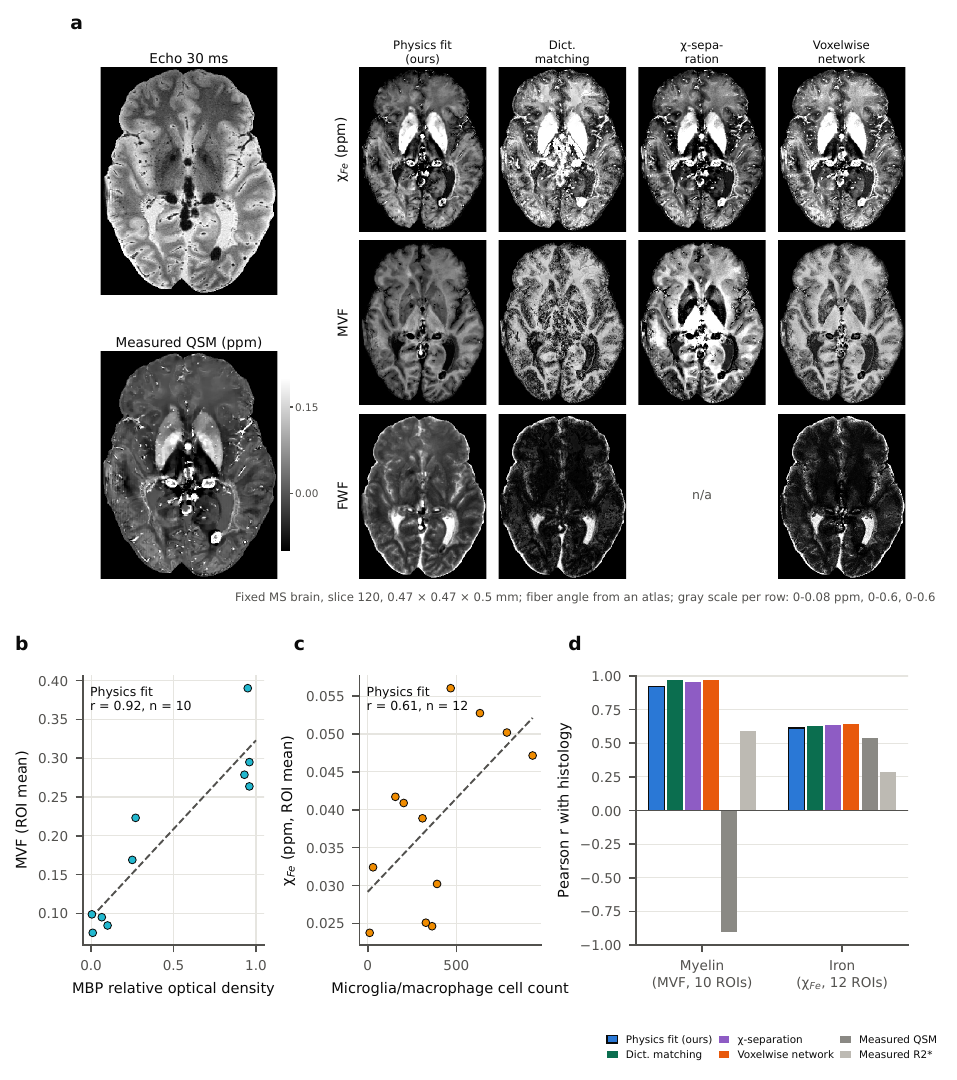}
  \caption{\textbf{Ex vivo multiple-sclerosis brain.} (a) Slice 120: echo at 30\,ms and measured QSM; \chife, \mvf and \fwf of the physics fit, dictionary matching, $\chi$-separation (no \fwf) and the voxelwise network (atlas fiber angle). (b,c) Fit ROI means vs histology with least-squares lines (myelin: 10 ROIs, iron: 12 ROIs). (d) Pearson $r$ with histology for every method and the raw signals; no difference between the methods is significant.}
  \label{fig:s_exvivo}
\end{figure*}

\paragraph{Ex vivo histology.}
\Cref{fig:s_exvivo} shows the specimen and all methods.
Lesions of interest were excised, embedded in paraffin and cut into 5\,\textmu m sections. Myelin basic protein (MBP) and CD68 (microglia/macrophages) were stained by immunohistochemistry with diaminobenzidine (DAB) as the chromogen, and ferric iron by DAB-enhanced Perls' Prussian blue; isotype controls and tissue without MBP or CD68 served as negative controls, and slides were digitized with a Mirax scanner.
Myelin is quantified as MBP optical density in 10 ROIs: head of the caudate nucleus, putamen, genu and splenium of the corpus callosum, frontal and parietal white matter, and 4 lesions. Iron is quantified as the count of iron-laden microglia/macrophages in 12 Perls' ROIs: the core, the paramagnetic rim and nearby normal-appearing white matter of each of 4 lesions.
Pearson correlations (myelin, 10 ROIs / iron, 12 ROIs): fit 0.92/0.61, dictionary matching 0.97/0.62, $\chi$-separation 0.95/0.64, voxelwise network 0.97/0.64, raw QSM $-0.91$/0.54, raw \rtwo 0.59/0.29 (\cref{fig:s_exvivo}d).
Spearman correlations: fit 0.84/0.60, dictionary matching 0.90/0.72, $\chi$-separation 0.84/0.65, voxelwise network 0.80/0.64, raw QSM $-0.64$/0.53, raw \rtwo 0.74/0.34.
The methods do not differ: a paired bootstrap over ROIs (10{,}000 resamples) finds no significant difference between the fit and any baseline (myelin $p=0.07$--0.20, iron $p=0.62$--0.80).
All model-based methods exceed measured \rtwo on both stains and measured QSM on iron.
Qualitatively, the baseline maps are more artifactual than the fit's (\cref{fig:s_exvivo}a): dictionary matching gives patchy \chife and speckled \mvf from its discrete entries, $\chi$-separation saturates \mvf in white matter with dark holes, and the voxelwise network produces grainy \mvf and \fwf, whereas the fit's maps follow the anatomy more smoothly.
Absolute \chife is compressed (0.024--0.056\,ppm).

\section{Healthy twins}
\label{sec:s_twins}
\begin{figure*}[!tp]
  \centering
  \includegraphics[width=\textwidth,height=0.85\textheight,keepaspectratio]{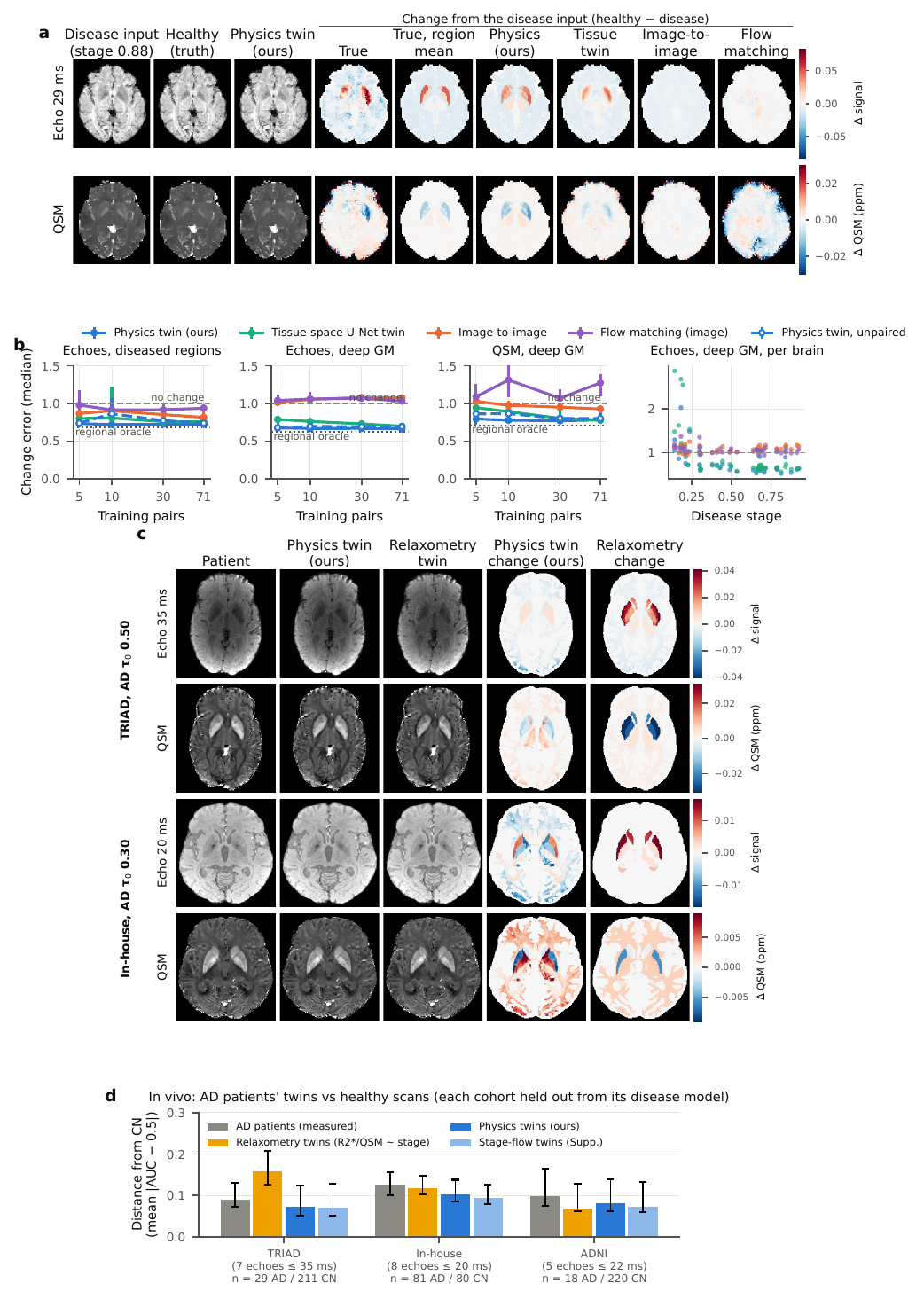}
  \caption{\textbf{Full version of main \cref{fig:twins}. Healthy twins.}
  (a) Synthetic test pair (stage 0.88): disease input, true healthy scan and physics twin; changes (late echo, QSM) of the truth, the truth averaged per region (the part a regional model can predict), and each twin.
  (b) Median change error (95\% bootstrap CI; 1 = no change) vs number of training pairs, and per brain vs stage; dashed: physics twin trained without pairing; dotted: regional oracle.
  (c) In vivo AD patients (TRIAD, \Cone): patient, physics twin and relaxometry twin (regional \rtwo/QSM regression on stage), and their changes.
  (d) Distance of AD patients and their twins from CN scans of the same cohort; each cohort is held out from its disease model.
  Panels (a,b) use the generator's stage and learned image-space twins, which need paired training data that exist only in simulation; (c,d) use the estimated stage.}
  \label{fig:s_twins_full}
\end{figure*}

\Cref{fig:s_twins_full} shows all panels of the healthy-twin figure, including in vivo patients' twins (c).
Unlike the relaxometry twin, the physics twin changes tissue components, so its edits follow the tissue texture and stay consistent between magnitude and QSM (\cref{fig:s_twins_full}c).

\paragraph{Further uses of twins.}
\emph{Personal baselines:} a patient scanned once gets an estimated pre-disease scan to compare against.
\emph{Training data:} twins and partial interventions yield disease/healthy image pairs at any stage, for supervised methods that need paired data that in vivo cohorts cannot provide.
\emph{Cross-site comparison:} the renderer can produce scans and twins at any echo times, so cohorts can be compared at a common protocol.

\paragraph{Regional oracle.}
The oracle of \cref{tab:twins} applies, to the disease scan's fitted maps, the shifts that move each region's mean to that of the fit of the true healthy scan, and renders them exactly as the physics twin.
An image-space variant (disease scan plus the region-mean true image change) gives 0.65/0.63/0.74.

\paragraph{v1 pairs.}
With the v1 disease (same form as the twin's model), median change errors with all pairs (echoes diseased / echoes deep GM / QSM deep GM) are: physics 0.52/0.64/0.62, tissue-space U-Net 0.47/0.64/0.64, image-to-image 0.58/1.24/0.86, flow matching 0.79/0.99/0.97. The tissue-space twin is slightly better in diseased regions with all pairs but worse with 5 pairs (deep GM 0.74 vs 0.65).

\paragraph{Null controls for in vivo twins.}
With the same cross-fit models and rendering (distance from CN, TRIAD/\Cone/ADNI): AD patients 0.089/0.125/0.099; physics twins 0.073/0.103/0.080; twins with permuted stages 0.077/0.102/0.076; random-direction edits of the same size 0.079/0.122/0.089; CN with stage $\ge$0.1, unedited 0.044/0.034/0.039 and their twins 0.029/0.031/0.026 (no overshoot).
The group metric cannot see the individual stage, and part of the apparent gain in TRIAD and ADNI is metric dilution; the learned direction clearly matters in \Cone, the largest AD group.

\paragraph{Per-patient stage test.}
Each AD twin is rendered on a stage grid (0 to 1, step 0.05); the distance to the cohort's CN is the Mahalanobis distance over the 14 \rtwo/QSM features (z-scored, covariance shrunk 0.2 to the diagonal).
For each patient we compare the twin at the patient's own estimated stage with twins at the other patients' stages; under any effect that is monotone in stage alone this fraction is 0.5 by symmetry.
Results (TRIAD $n=29$ / \Cone $n=81$ / ADNI $n=18$): median distance 3.27/4.48/3.50 at the own stage vs 3.45/4.60/3.72 at others' stages; own stage beats 0.75/0.79/0.83 of the others (83/90/94\% of patients above 0.5; Wilcoxon $p=2{\cdot}10^{-6}$/$4{\cdot}10^{-14}$/$2{\cdot}10^{-5}$); the distance-minimizing stage correlates with the estimated stage ($\rho=0.27/0.63/0.76$).

\paragraph{Longitudinal check.}
TRIAD has repeat scans (177 subjects with two or more, 0.8--5.7 years apart); every scan was staged on its own by the model trained on \Cone and ADNI.
For the 18 subjects whose first scan is control-like ($\tau<0.05$) and whose last scan is staged ($\tau\ge0.1$; median 0.41, 2.2 years later), we compared the healthy twin of the last scan, which uses nothing from the first scan, with the person's own first scan (RMS over the 21 regional $z$ features).
The twin is closer than the unedited last scan in 72\% of subjects (median 0.96 vs 1.00; Wilcoxon $p=0.03$), but twins edited with randomly permuted stages gain almost as much (median gain 0.071 vs 0.053, permutation $p=0.09$).
The twin moves toward the person's earlier state, but this small sample cannot show that the individual stage matters.

\begin{figure*}[!tp]
  \centering
  \includegraphics[width=0.8\textwidth]{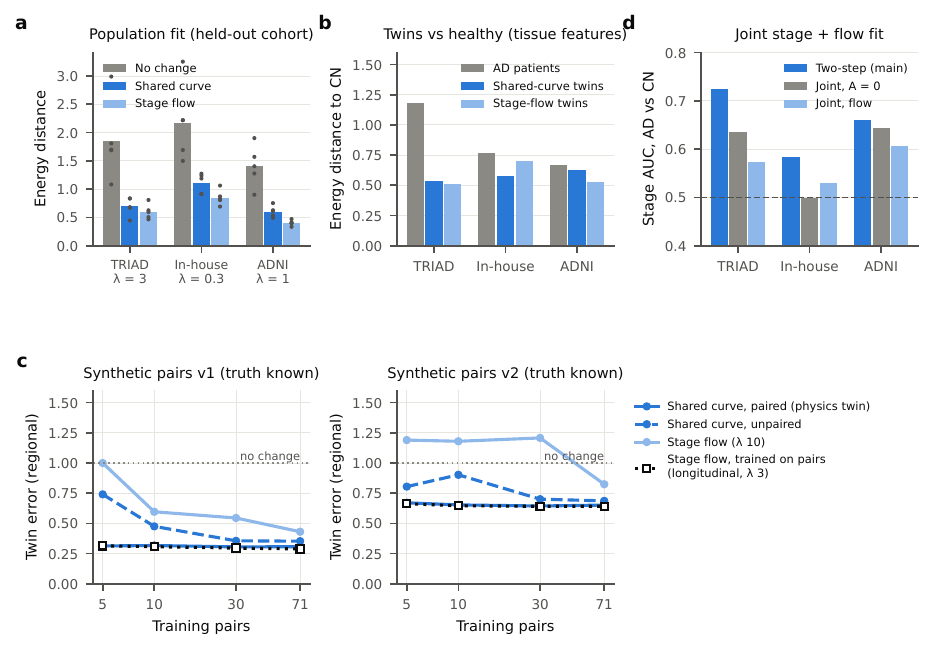}
  \caption{\textbf{Stage as a flow} (each cohort held out). (a) Population fit: held-out CN pushed forward to each stage bin vs observed subjects (energy distance). (b) Twins of held-out AD patients vs held-out CN (energy distance, tissue features). (c) Synthetic pairs: twin error vs training pairs (v1, v2); dotted: flow trained on pairs as two-point trajectories. (d) Joint stage and flow fit: AD vs CN AUC.}
  \label{fig:s_flow}
\end{figure*}

\paragraph{Stage as a flow.}
We generalized the shared trajectory to a flow $v=g'(\tau)+r(y,\tau)$ with a linear residual field shrunk by $\lambda$ ($\lambda\to\infty$ gives the shared curve), trained with minibatch optimal transport between adjacent stage bins (\cref{fig:s_flow}).
It fits the held-out AD population better (energy distance TRIAD 0.60 vs 0.69, \Cone 0.85 vs 1.11, ADNI 0.40 vs 0.60), and its rendered twins score slightly better in \cref{fig:twins}c (0.070/0.095/0.072), but on synthetic pairs its twins are less accurate than the shared curve (all 71 pairs, $\lambda=10$: v1 0.43 vs 0.31, v2 0.82 vs 0.65); trained on the pairs as two-point trajectories it ties the shared curve (0.63--0.64 vs 0.65).
The shared curve therefore stays the disease model.

\section{Disease stage}
\label{sec:s_stage}
\begin{figure*}[!tp]
  \centering
  \includegraphics[width=\textwidth,height=0.9\textheight,keepaspectratio]{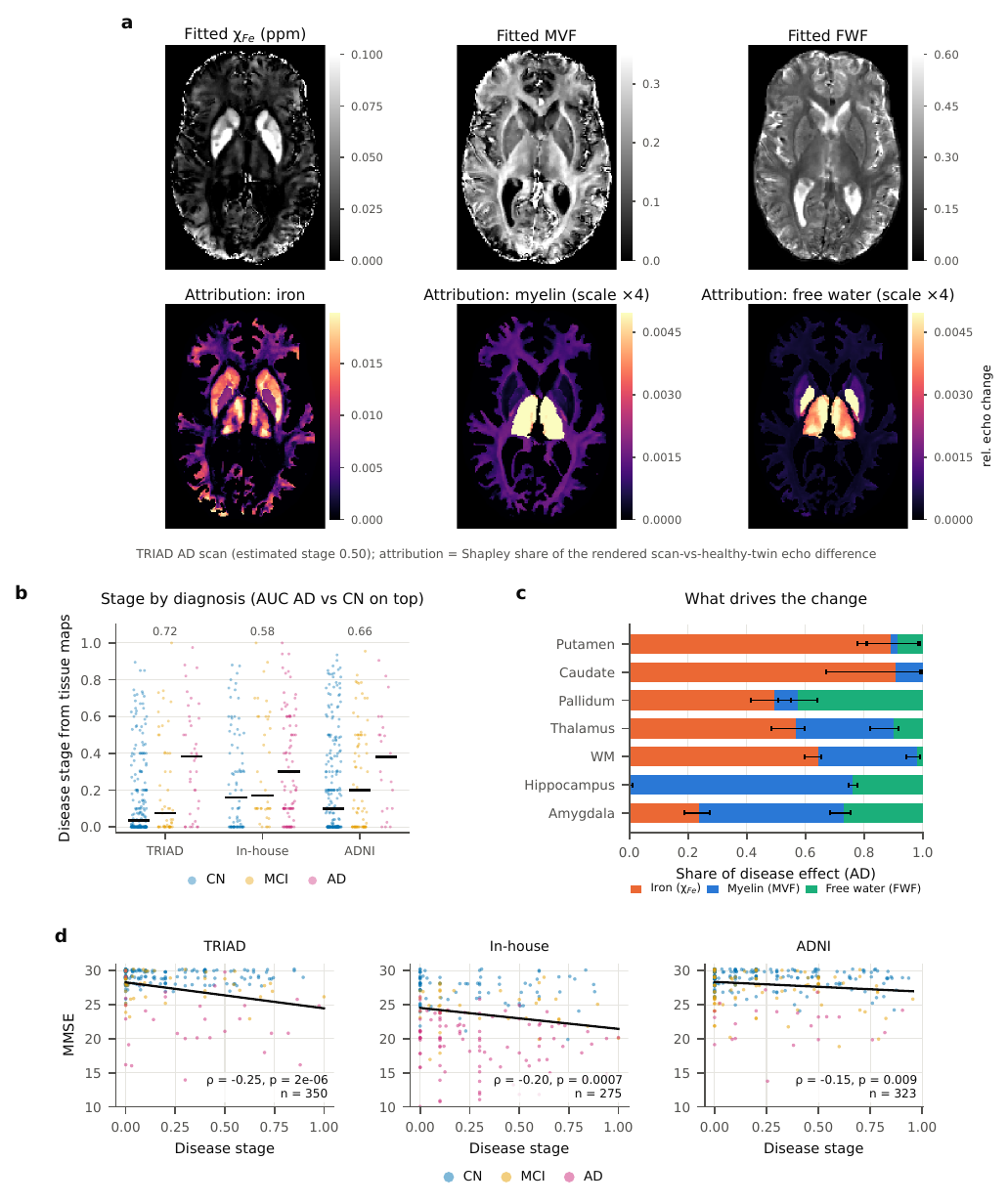}
  \caption{\textbf{Full version of main \cref{fig:ad}. Alzheimer's disease.}
  (a) TRIAD AD patient (stage 0.50): fitted \chife, \mvf and \fwf, and Shapley attribution of the rendered patient-vs-twin echo difference to iron, myelin and free water (myelin and free water at 4$\times$ color scale).
  (b) Held-out stage by diagnosis (AUC AD vs CN on top).
  (c) Share of the attributed AD effect per region.
  (d) Stage vs MMSE per held-out cohort with least-squares lines.}
  \label{fig:s_ad_full}
\end{figure*}

\begin{figure}[!tp]
  \centering
  \includegraphics[width=\linewidth]{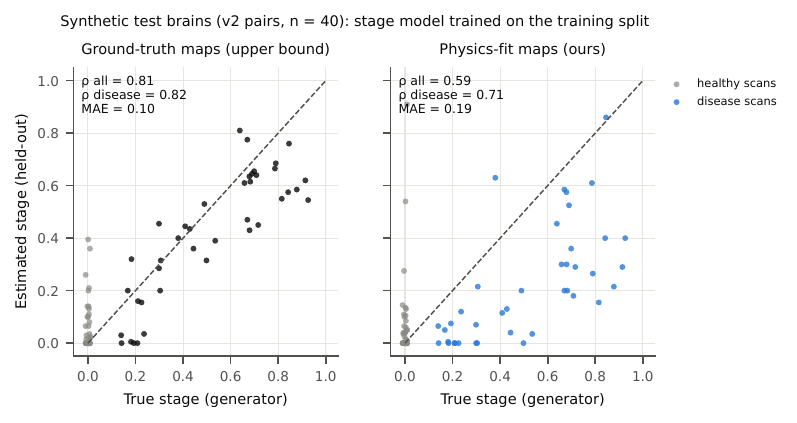}
  \caption{\textbf{Stage on synthetic test brains:} estimated vs true stage from ground-truth maps (upper bound) and from physics-fit maps.}
  \label{fig:s_stage_syn}
\end{figure}

\Cref{fig:s_ad_full} shows all panels of the Alzheimer's figure, including fitted maps and stage vs MMSE.
\paragraph{Accuracy on synthetic data.}
On held-out v2 pairs, stages estimated from ground-truth maps correlate with the true stage ($\rho=0.81$, MAE 0.10), and from physics-fit maps $\rho=0.59$ (0.71 on disease scans; MAE 0.19); fit-map stages are compressed because fitted regional changes are smaller than the true ones (\cref{fig:s_stage_syn}).

\begin{figure*}[!tp]
  \centering
  \includegraphics[width=0.85\textwidth]{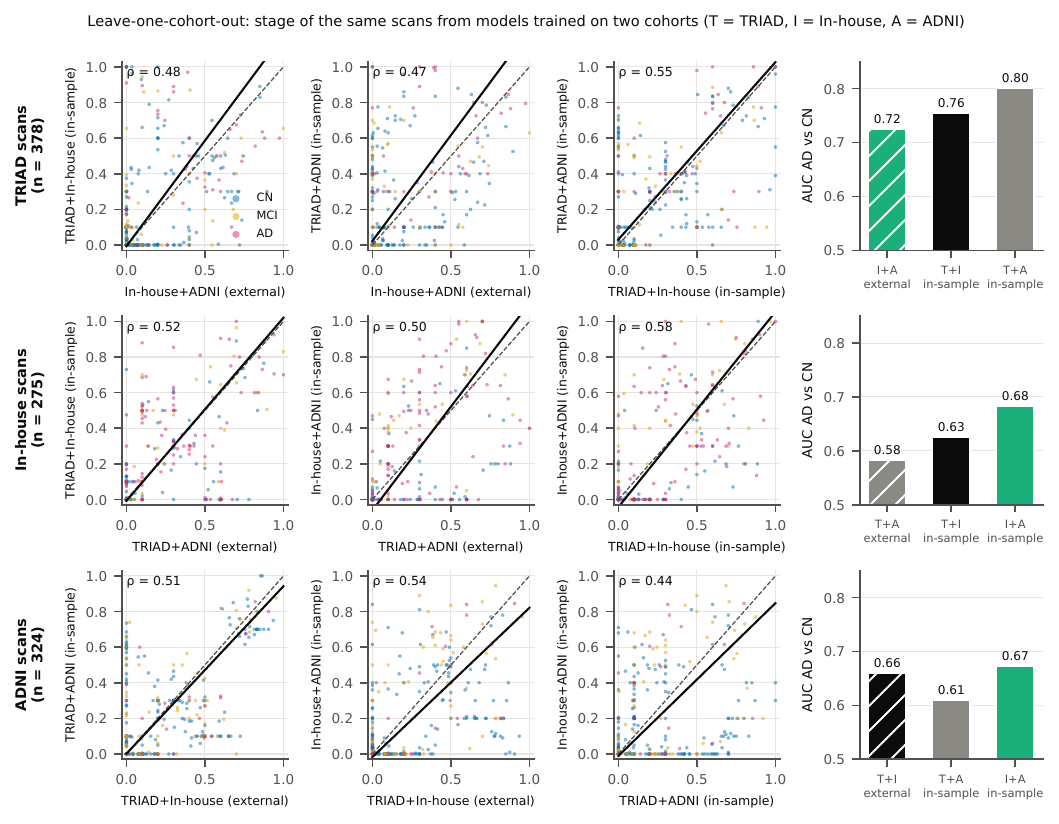}
  \caption{\textbf{Leave-one-cohort-out reproducibility:} stages of the same scans from models trained on two cohorts (external vs in-sample; Deming lines) and AUC AD vs CN.}
  \label{fig:s_repro}
\end{figure*}

\begin{figure*}[!tp]
  \centering
  \includegraphics[width=\textwidth,height=0.9\textheight,keepaspectratio]{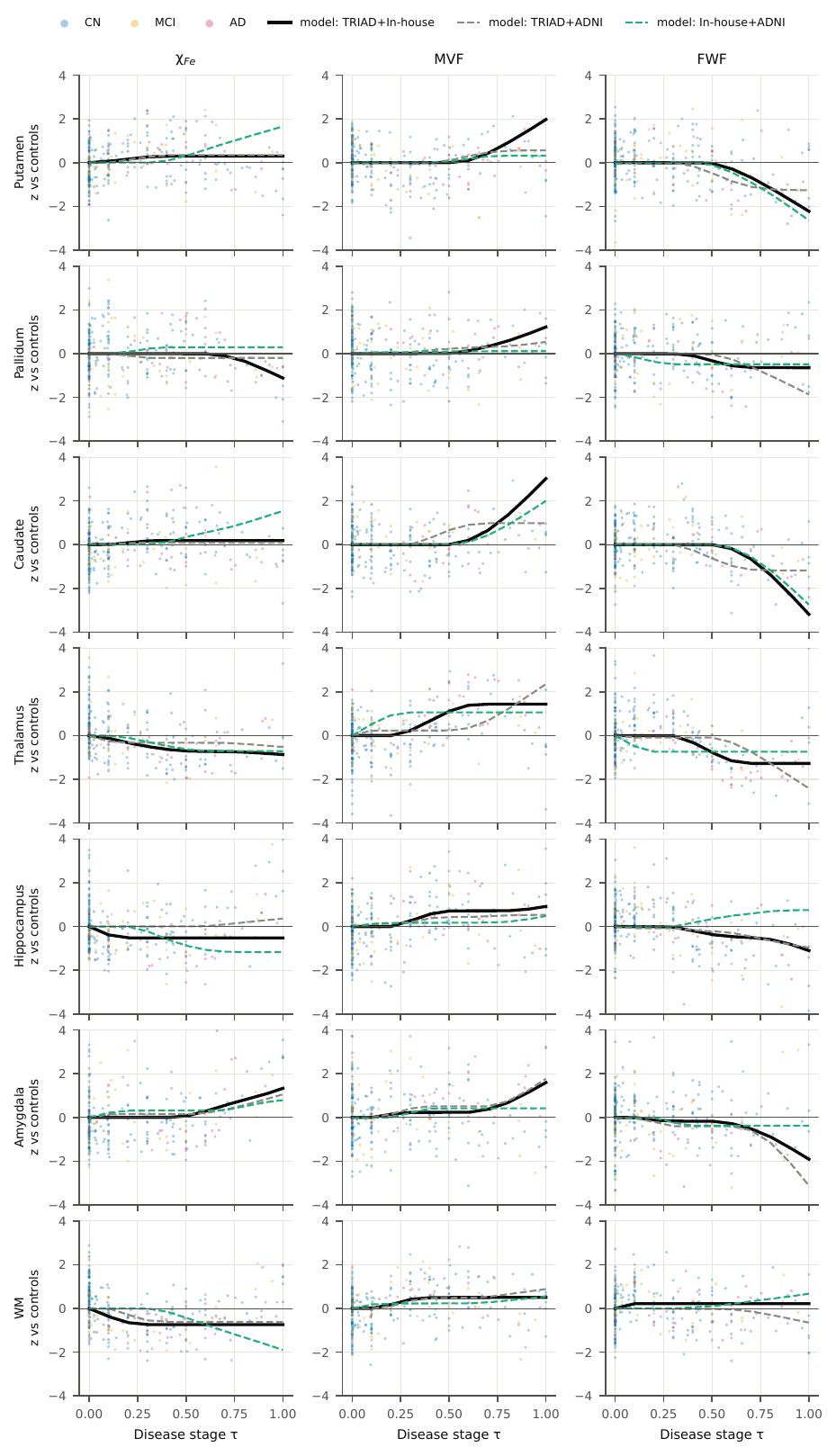}
  \caption{\textbf{Learned trajectories} $g_k(\tau)$ (z vs age- and sex-matched controls) of the models trained on pairs of cohorts.}
  \label{fig:s_traj}
\end{figure*}

\paragraph{Reproducibility.}
Leave-one-cohort-out models give external AUCs 0.04--0.10 below in-sample; individual stages of the same scans agree moderately across models ($\rho=0.47$--0.54) and learned trajectories agree well ($\rho=0.57$--0.88), much better than single-cohort models (\cref{fig:s_repro,fig:s_traj}).
Robust trajectory directions: putamen \chife up; putamen, caudate and thalamus \fwf down; thalamus \mvf up; white-matter \chife down.
The stage clusters at multiples of 0.1, the knots of the piecewise-linear trajectories.

\paragraph{Regions.}
Cortex is reliable (ICC 0.75--0.87) but adding it changes held-out AUC by $-0.06$ to $+0.06$ (significant only in TRIAD, where it is worse), and cortical changes are likely partial-volume driven; we use subcortical regions and white matter.

\paragraph{Trajectory directions.}
Thalamic and hippocampal effects are present in the raw AD$-$CN differences and unchanged at 3-voxel ROI erosion; measured QSM is lower in AD in thalamus ($z=-0.56/-0.52/-0.37$), while \rtwo is not; whole-brain re-referencing of QSM changes little.

\begin{figure}[!tp]
  \centering
  \includegraphics[width=\linewidth]{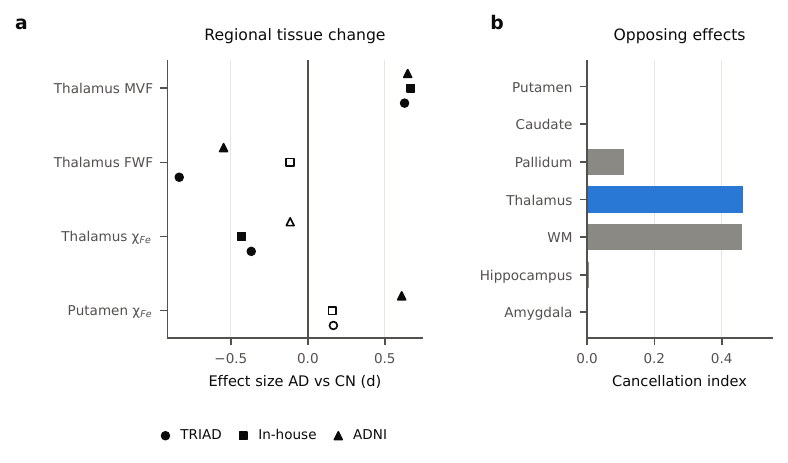}
  \caption{\textbf{AD effects.} (a) AD vs CN effect sizes of fitted tissue parameters in deep gray matter, three cohorts. (b) Cancellation index per region: how much opposite-signed component effects cancel in the rendered signal.}
  \label{fig:s_ad}
\end{figure}

\begin{figure*}[!tp]
  \centering
  \includegraphics[width=0.8\textwidth]{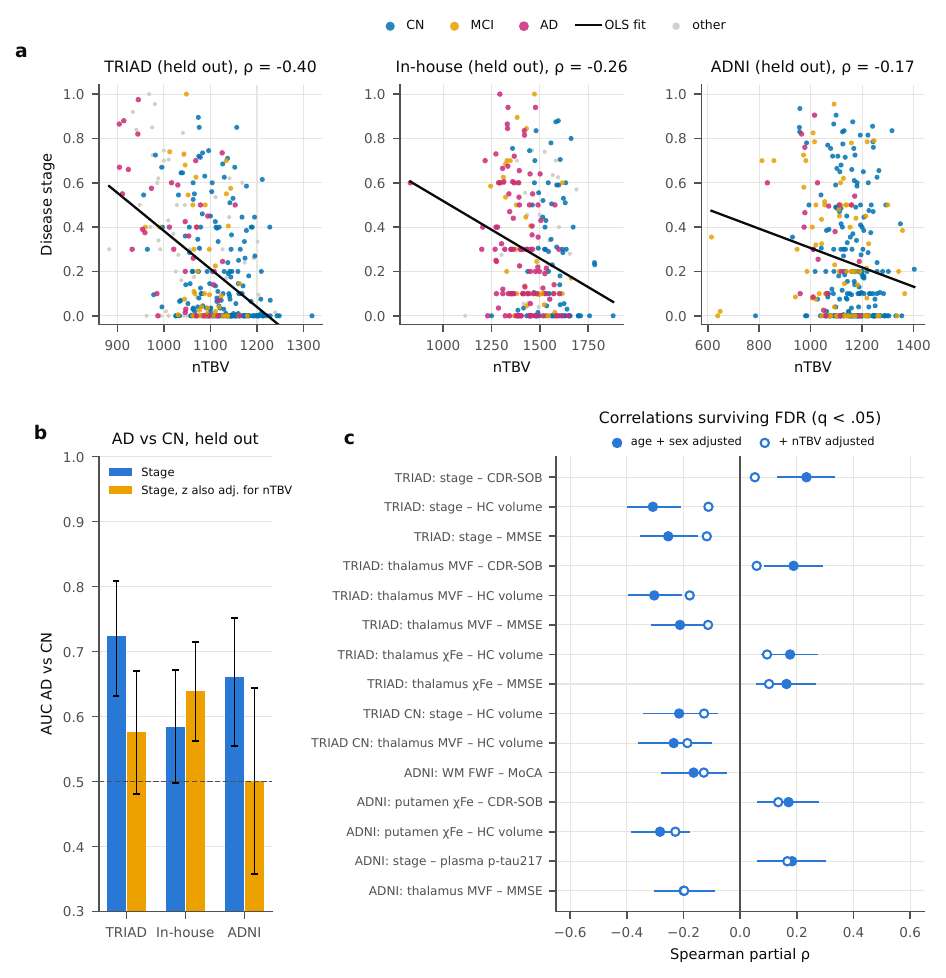}
  \caption{\textbf{Stage, atrophy and clinical correlates} (each cohort held out). (a) Stage vs nTBV with least-squares line. (b) AUC AD vs CN for the stage and with z-scores also adjusted for nTBV (bootstrap 95\% CI). (c) Partial Spearman correlations surviving FDR, adjusted for age and sex (filled) and also for nTBV (open).}
  \label{fig:s_atrophy}
\end{figure*}

\paragraph{Atrophy and biomarkers.}
\Cref{fig:s_atrophy}: the stage correlates with normalized brain volume (nTBV; $\rho=-0.40/-0.26/-0.17$); additionally adjusting the tissue z-scores for nTBV reduces AD--CN AUC to 0.58/0.64/0.50; nTBV alone gives 0.85/0.76/0.85 and adding the stage does not help.
In ADNI the stage does not correlate with amyloid or tau PET; only plasma pT217 ($\rho=0.18$).
Attribution is unchanged in substance when the stage models are refitted with nTBV regressed out: the iron / myelin / free-water shares of \cref{fig:ad}c move by at most 0.14 (putamen 0.85/0.09/0.06, caudate 0.79/0.21/0.00, pallidum 0.51/0.10/0.39, thalamus 0.56/0.31/0.14, white matter 0.61/0.29/0.09, hippocampus 0.00/0.69/0.31), and the dominant component is the same in every region.
The progression rate is not identifiable from the available follow-up; the stage measures severity and cannot be read as time since onset.
AD--CN effect sizes and the cancellation index per region are in \cref{fig:s_ad}.

\section{Attribution validation}
\label{sec:s_shapval}
To test whether Shapley attribution recovers the component that changed, we generated 37 synthetic test subjects five times with all random draws shared: healthy, and with only iron, only myelin or only free water changed (the regional stage-1 amplitudes of the v2 disease), plus a thalamic mix of iron decrease and myelin increase.
Every scan was fitted with the standard pipeline; the patient is the fit of the changed scan and the twin the fit of the same subject's healthy scan (an oracle twin, isolating the inverse problem).
Attribution follows \cref{sec:explain}; the same computation on the true maps is the reference.
Because the generator renders each voxel from its nearest dictionary entries, the true maps of unchanged components jitter voxelwise, and the per-voxel echo energy credits them even with true maps (myelin-only change in white matter: 0.49 to myelin).
We therefore score the regional share $|\bar\phi_c|/\sum_{c'}|\bar\phi_{c'}|$ of the region-mean signed attribution $\bar\phi_c$, which is clean on the true maps (\cref{tab:s_shapval}).
Iron changes are attributed reliably in deep gray matter; myelin and free-water changes are recovered at about half, mostly through myelin--free-water confusion rather than leakage into iron; with opposing thalamic changes both signs are correct but iron is over-weighted.
The attributions in \cref{fig:ad} should be read with these recovery rates. For in vivo twins, whose edits are smooth regional shifts, the voxel-energy shares of \cref{fig:ad}c and the regional signed shares agree within 0.02 in every region.
\begin{table}[H]
  \centering\footnotesize\setlength{\tabcolsep}{3pt}
  \caption{\textbf{Attribution recovery} (37 subjects, median): regional share assigned to the changed component, fit (true maps). Regions shown where the component was changed.}
  \label{tab:s_shapval}
  \begin{tabular}{llc}
    \toprule
    Change & Region & Share to changed component \\
    \midrule
    Iron & Putamen / Pallidum & 0.85 (0.93) / 0.88 (0.93) \\
         & Caudate / Thalamus & 0.62 (0.96) / 0.80 (0.92) \\
         & White matter & 0.74 (0.92) \\
    Free water & Deep GM, WM, GM & 0.45--0.66 (0.90--0.98) \\
    Myelin & Thalamus / WM & 0.50 (0.75) / 0.47 (0.78) \\
    Thalamic mix & Thalamus, iron / myelin & 0.57 / 0.28 (0.49 / 0.47) \\
    \bottomrule
  \end{tabular}
\end{table}

\section{Acquisition planning}
\label{sec:s_planning}
\begin{figure*}[!tp]
  \centering
  \includegraphics[width=0.9\textwidth]{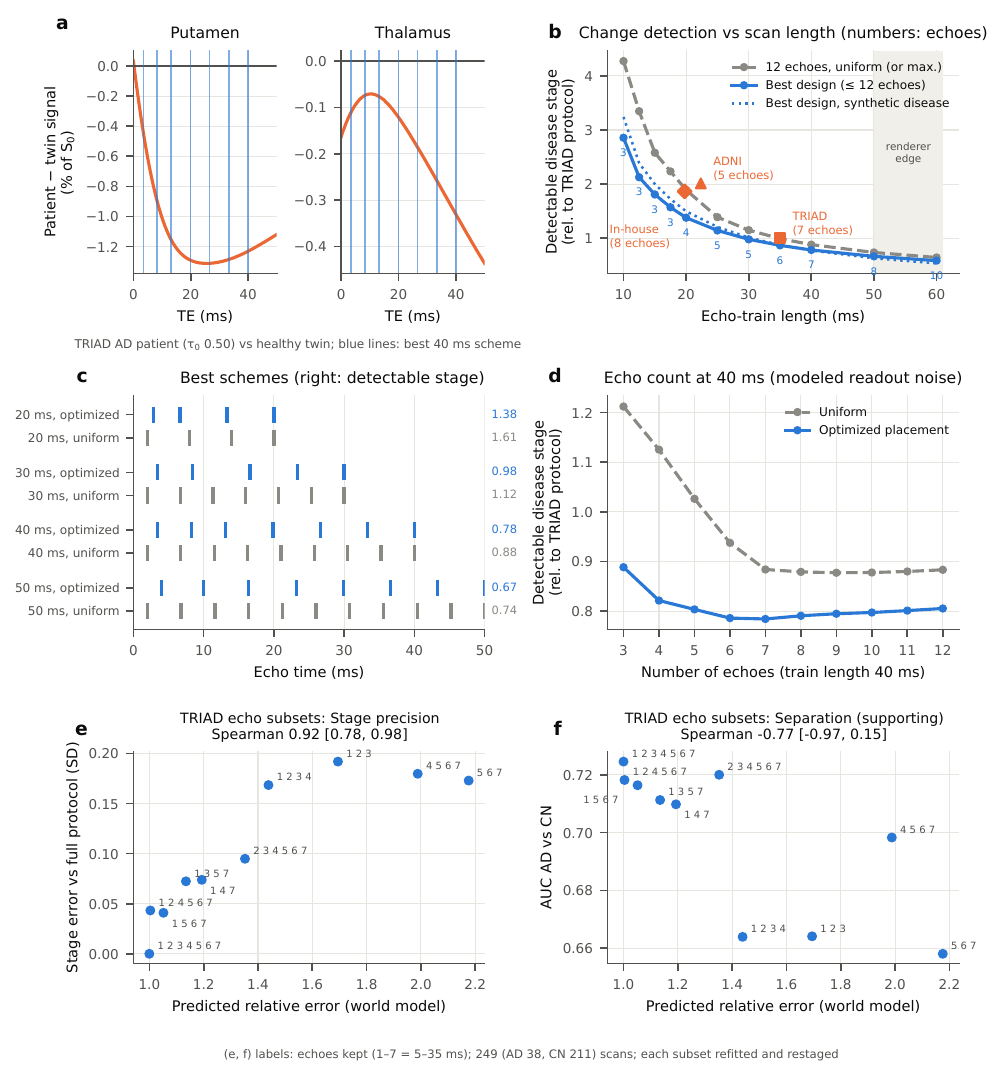}
  \caption{\textbf{Acquisition planning, all panels.}
  (a) Rendered patient minus healthy-twin decay in putamen and thalamus (TRIAD AD patient, stage 0.50); blue: best 40\,ms schedule.
  (b) Detectable stage relative to the TRIAD protocol vs echo-train length (as \cref{fig:planning}a).
  (c) Best and uniform schedules at 20--50\,ms.
  (d) Echo count at 40\,ms under the readout-noise model.
  (e,f) TRIAD echo subsets refitted and restaged: predicted relative error vs measured stage error (as \cref{fig:planning}b) and vs AD--CN AUC.}
  \label{fig:s_planning}
\end{figure*}

\Cref{fig:s_planning} is the full version of \cref{fig:planning}.

A synthetic disease direction gives nearly the same designs.
The optimum depends on the assumed readout overhead (0.7\,ms flyback).
The most informative echo time lies near $1/R_2^*$ of the target tissue, a known result.
On the nine TRIAD subsets, ranking by the world model's predicted error correlates with the observed stage error at $\rho=0.92$, vs 0.47 (echo count), 0.55 (last echo time) and 0.49 (first echo time); with AD--CN AUC at 0.77 vs 0.75/0.50/0.25.
Dropping echo 1 from six echoes doubles the stage error, and at equal echo count, keeping echoes 1,\,5,\,6,\,7 gives a 4.4$\times$ smaller stage error than 4,\,5,\,6,\,7.
A Cram\'er--Rao bound through a mono-exponential decay plus an independent QSM measurement (voxel $R_2^*$ and its change per unit stage from log-linear fits to the same tissue states) ranks the subsets equally well ($\rho=0.93$ [0.82, 0.98]; its predictions correlate with the world model's at 0.97 over all 98 subsets).
Fitting one scale per model to the observed stage SDs (nested estimators: SD $\propto\sqrt{r^2-1}$ for predicted relative error $r$) does not separate them either (RMS log error 0.48 world model vs 0.58 exponential; the world model is closer for early-only subsets, the exponential bound for late-only ones).
This test therefore validates bound-based echo placement in general; the renderer contributes the disease direction in iron, myelin and water, which the protocol comparisons and optimized designs need.
\Cref{tab:s_subsets} lists all subsets.
\begin{table}[H]
  \centering\footnotesize\setlength{\tabcolsep}{4pt}
  \caption{\textbf{TRIAD echo subsets} (249 scans: 38 AD, 211 CN), sorted by the world model's predicted relative stage error (full protocol = 1); Exp.: the same bound through a mono-exponential + QSM model. Echo $k$ is at $5k$\,ms. Stage SD: standard deviation of the subset's stage minus the full-protocol stage; AUC: AD vs CN.}
  \label{tab:s_subsets}
  \begin{tabular}{lcccc}
    \toprule
    Echoes kept & Predicted & Exp. & Stage SD & AUC \\
    \midrule
  1--7 (full) & 1.00 & 1.00 & 0.000 & 0.72 \\
  1,2,4,5,6,7 & 1.00 & 1.00 & 0.043 & 0.72 \\
  1,5,6,7 & 1.05 & 1.05 & 0.041 & 0.72 \\
  1,3,5,7 & 1.13 & 1.14 & 0.072 & 0.71 \\
  1,4,7 & 1.19 & 1.19 & 0.074 & 0.71 \\
  2,3,4,5,6,7 & 1.35 & 1.23 & 0.095 & 0.72 \\
  1,2,3,4 & 1.44 & 1.55 & 0.168 & 0.66 \\
  1,2,3 & 1.69 & 1.80 & 0.192 & 0.66 \\
  4,5,6,7 & 1.99 & 1.76 & 0.180 & 0.70 \\
  5,6,7 & 2.18 & 1.98 & 0.173 & 0.66 \\
    \bottomrule
  \end{tabular}
\end{table}

\end{document}